\documentclass[10pt,twocolumn,letterpaper]{article}

\usepackage[pagenumbers]{cvpr} 

\renewcommand{\paragraph}[1]{\vspace{.5em}\noindent\textbf{#1.}}

\usepackage{soul}
\setuldepth{foobar}

\usepackage{amsmath,amssymb}
\usepackage{booktabs}
\usepackage{graphicx}
\usepackage{float}
\usepackage{multirow}
\usepackage{tabularx}
\usepackage{array}
\usepackage[table]{xcolor}
\definecolor{optcolor}{RGB}{232,240,247}   
\definecolor{ffcolor}{RGB}{242,237,247}    
\definecolor{ourscolor}{RGB}{252,239,223}  
\newcolumntype{C}{>{\centering\arraybackslash}X}
\usepackage{url}
\usepackage{cuted}      

\makeatletter
\@ifpackageloaded{lineno}{%
  \RemoveFromHook{build/column/before}[lineno]
  \AddToHook{build/column/after}[stylegs-lineno]{%
    \setbox\@outputbox\vbox{%
      \boxmaxdepth\@maxdepth
      \protected@write\@auxout{}{%
        \string\def\string\@LN@column{\if@firstcolumn1\else2\fi}}%
      \box\@outputbox}%
  }%
}{}
\makeatother

\definecolor{cvprblue}{rgb}{0.21,0.49,0.74}
\usepackage[pagebackref,breaklinks,colorlinks,allcolors=cvprblue]{hyperref}

\def\confName{CVPR}
\def\confYear{2027}

\title{Lifting 2D Stylizers to 3D: Plug-and-Play Style Transfer for Gaussian Splatting}

\author{Peiqi Wang$^{*}$\quad Yanjia Li$^{*}$\quad Ruizeng Li\quad Youcheng Cai\quad Ligang Liu\\
University of Science and Technology of China\\
\vspace{0.3em}\small $^{*}$Equal contribution
}

\begin{document}
\maketitle
\begin{strip}
  \centering
  
  \includegraphics[width=\textwidth]{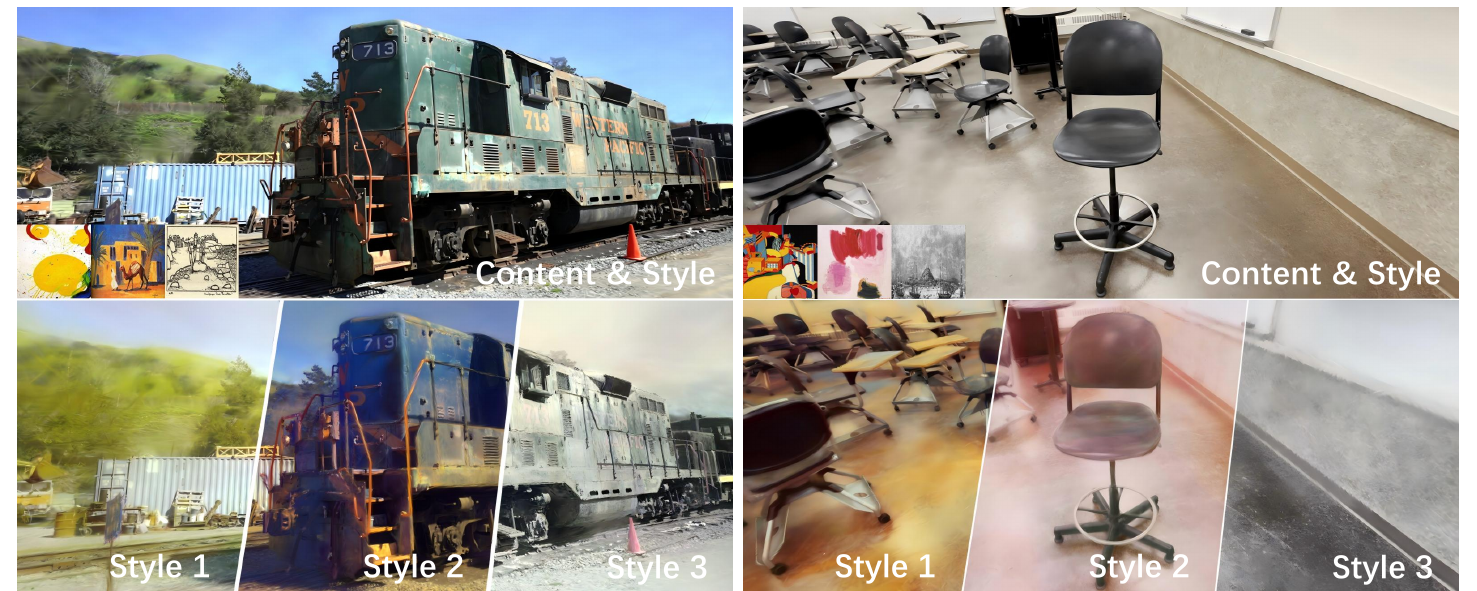}
  \captionsetup{hypcap=false}
  \captionof{figure}{StyleLift3D lifts diverse styles from 2D stylizers into existing 3D Gaussian Splatting scenes, enabling consistent stylized 3D rendering across both indoor and outdoor environments.}
  \label{fig:teaser}
  \captionsetup{hypcap=true}

  \vspace{1.5em}
\end{strip}

\begin{abstract}
We present StyleLift3D, a plug-and-play feed-forward framework for transferring expressive 2D stylization to existing 3D Gaussian Splatting scenes. Existing methods typically require per-scene optimization or reconstruct a new stylized representation, while independently stylized multi-view images provide inconsistent supervision across viewpoints. StyleLift3D instead lifts such 2D style cues directly into a coherent 3D representation in a single forward pass. Our framework combines three components: Geometry-Aligned Style Lifting aligns multi-view style features with the content scene; Octree-Local Style Fusion establishes fine-grained style-content correspondence through scalable local cross-attention; and Structure-Preserving Gaussian Decoding predicts residual appearance and bounded geometry updates, with optional dynamic splitting for additional capacity. By performing style fusion directly in 3D, StyleLift3D preserves scene structure while maintaining consistent stylization across novel viewpoints. Experiments on diverse scenes, styles, and 2D stylizers demonstrate improved content fidelity, favorable overall user-study preference, efficient single-forward lifting, and plug-and-play compatibility with multiple 2D stylizers, compared with the evaluated optimization-based and feed-forward baselines. The code will be made publicly available upon acceptance.
\end{abstract}
\section{Introduction}
\label{sec:introduction}
Recently, 3D scene stylization has attracted growing interest. The task is to synthesize a 3D scene characterized by the visual appearance of a reference artwork. Depending on whether an existing 3D representation is edited, related methods can be divided into two paths: \emph{3D Style Transfer} and \emph{3D Stylized Reconstruction}. 

\begin{table}[t]
  \centering
  \caption{Comparison of 3D stylization methods. }
  \label{tab:method-comparison}

  \newcommand{\methodyes}{\textcolor{green!48!black}{$\checkmark$}}
  \newcommand{\methodno}{\textcolor{red!78!black}{$\times$}}
  \footnotesize
  \setlength{\tabcolsep}{2pt}
  \renewcommand{\arraystretch}{1.12}

  \begin{tabular*}{\linewidth}{@{\hspace{2pt}\extracolsep{\fill}}lcccc@{\hspace{2pt}}}
  \toprule
    Method
      & \begin{tabular}[c]{@{}c@{}}Edits exist\\3D scenes\end{tabular}
      & \begin{tabular}[c]{@{}c@{}}Scene\\zero-shot\end{tabular}
      & \begin{tabular}[c]{@{}c@{}}Style\\zero-shot\end{tabular}
      & \begin{tabular}[c]{@{}c@{}}Plug-and-Play\\stylizer\end{tabular} \\
  \midrule
  ARF, SNeRF     & \methodyes & \methodno  & \methodno & \methodno \\
  StyleRF, StyleGaussian       & \methodyes & \methodno  & \methodyes & \methodno \\
  Styl3R, Stylos, AnyStyle        & \methodno  & \methodyes & \methodyes & \methodno \\
  A$^{3}$GS     & \methodyes & \methodyes & \methodyes & \methodno \\
  \midrule
  \textbf{StyleLift3D} & \methodyes & \methodyes & \methodyes & \methodyes \\
  \bottomrule
\end{tabular*}
\end{table}

\emph{3D Style Transfer} typically applies a reference style to an existing scene represented as NeRF or 3DGS\citep{kerbl2023}. Optimization-based methods rely on scene-specific fitting processes, for example, StyleGaussian supports instant style switching through scene-specific training\citep{stylegaussian2024}. These methods can exploit the structure of the input scene but require scene adaptation costs. Feed-forward methods represented by A$^{3}$GS further reduce this overhead\citep{a3gs2025}, enabling new scenes to complete style transfer without training.

The development of feed-forward 3D reconstruction has driven \emph{3D Stylized Reconstruction} methods. Methods such as Stylos and AnyStyle introduce style conditions into the image-to-3D pipeline and generate stylized Gaussian scenes through feed-forward inference\citep{stylos2025,anystyle2026}. Such methods do not require pre-provided 3D assets and are suitable for constructing stylized scenes from image observations. However, their output structure is inferred from input images rather than inheriting an existing 3D representation, which may introduce geometric deviations. Therefore, performing style transfer on existing assets still has research value.

2D stylization methods have demonstrated complementary capabilities. AttenST coordinates style expression and content preservation through attention injection\citep{attenst2025}, inversion, and content-aware modulation; StyleSSP suppresses content leakage in the style reference and preserves the input layout by improving the sampling starting point\citep{stylessp2025}; StyleGallery supports local style assignment and personalized customization through semantic region matching\citep{stylegallery2026}. These complementary capabilities motivate a different paradigm: rather than re-implementing stylization within 3D representations, we can decouple 2D style generation from 3D style propagation, letting a 3D scene inherit the strengths of 2D stylizers through a unified interface. We raise a core question: \emph{Can an existing 3DGS scene serve as a structural anchor for expressive 2D-to-3D style transfer while preserving content and cross-view coherence?}

A solution is to render multiple viewpoints from the 3D scene, process them with a 2D stylizer, and then fuse the stylized results back into 3D. However, independently processed views may produce different colors, textures, and local structural changes for the same 3D surface. Fitting these inconsistent observations not only requires per-scene optimization but may produce blurred textures, ghosting, and unstable novel-view appearance. To achieve efficient feed-forward transfer, two challenges need to be solved: first, how to geometrically align cross-view inconsistent, spatially varying style features with irregular Gaussian primitives while preserving the content structure of the input scene; second, how to extend feature fusion to large-scale scenes without losing fine-grained local style information.

To address these challenges, we propose \textbf{StyleLift3D}, a plug-and-play feed-forward framework that lifts expressive 2D stylization into an existing 3DGS scene. Its interface accepts multi-view guidance from off-the-shelf 2D stylizers 
without modifying or retraining them. First, \textbf{Geometry-Aligned Style Lifting (GASL)} uses depth to anchor stylized multi-view features in the content coordinate frame, while a pointwise encoder converts the input Gaussians into geometry-preserving content tokens. 
Second, \textbf{Octree-Local Style Fusion (OLSF)} partitions the shared 3D space into octree leaves and performs cross-attention only among spatially aligned content and style features within each leaf, enabling local correspondence without the prohibitive cost of global interaction. Finally, \textbf{Structure-Preserving Gaussian Decoding (\textbf{SPGD})} predicts residual appearance and bounded geometry updates, with optional dynamic splitting providing capacity for fine-grained stylization. By fusing style once in 3D, StyleLift3D produces a coherent representation that can be rendered consistently from arbitrary viewpoints without per-scene optimization. Experiments across diverse scenes and styles demonstrate strong style fidelity, multi-view consistency, efficiency, and generalization relative to both optimization-based and feed-forward baselines.

Table~\ref{tab:method-comparison} summarizes how scene representation and optimization requirements shape this task. Early methods such as ARF and SNeRF stylize an existing radiance field by iteratively optimizing its appearance for each scene and reference style. StyleRF and StyleGaussian retain scene-specific training but allow a fitted scene to adopt new styles without re-optimization. In \emph{3D Stylized Reconstruction}, Styl3R, Stylos, and AnyStyle infer a stylized Gaussian scene from content views and a separate style reference. In feed-forward \emph{3D Style Transfer}, A$^{3}$GS and StyleLift3D apply a reference style directly to an existing Gaussian scene. StyleLift3D lets users choose the 2D stylizer providing multi-view guidance while keeping the 3D network fixed.

Our main contributions are summarized as follows:
\begin{itemize}
\item We introduce StyleLift3D, a plug-and-play feed-forward framework that lifts the outputs of off-the-shelf 2D stylizers into existing 3DGS scenes. It produces a coherent stylized 3D representation in a single forward pass, requiring neither per-scene optimization nor reconstruction from stylized views.

\item We develop a geometry-aware style propagation architecture comprising GASL, OLSF, and SPGD, which respectively lift multi-view style evidence into a shared 3D space, establish local style-content correspondence through scalable octree-local attention, and decode structure-preserving appearance and geometry updates with optional dynamic splitting.

\item We construct a 9K-scale multi-view stylization dataset that pairs existing 3DGS scenes with independently stylized observations from diverse 2D stylizers and WikiArt styles, providing large-scale supervision for learning coherent 3D stylization from inconsistent 2D views.
\end{itemize}
\section{Related Work}

\label{sec:related-work}

\subsection{2D Style Transfer}
\label{sec:rw-2d-style}

Neural style transfer was introduced by matching the Gram statistics of deep features \citep{gatys2016}, then accelerated to real-time inference with perceptual feed-forward networks \citep{johnson2016}. AdaIN further enabled arbitrary-style transfer by aligning channel-wise feature statistics \citep{huang2017}. More recently, diffusion models have provided stronger generative priors and flexible conditional control \citep{controlnet2023}. Training-free methods such as StyleSSP \citep{stylessp2025}, StyleGallery \citep{stylegallery2026}, and AttenST \citep{attenst2025} exploit these priors to produce expressive stylization from image references without task-specific model training. However, independently stylizing multiple views can introduce conflicting textures, colors, and structures, since per-image generation does not explicitly enforce consistency across shared 3D surfaces. StyleLift3D treats these stylizers as interchangeable guidance generators, separating their expressive image synthesis capabilities from the task of consistent 3D editing. It aligns and fuses their potentially inconsistent outputs within a shared Gaussian representation.

\subsection{3D Style Transfer}
\label{sec:rw-3dgs-style}

3D scene style transfer edits an existing 3D representation by applying a reference style to its appearance and possibly geometry while preserving scene content. For 3DGS, methods primarily use scene-specific fitting or general feed-forward transfer. StyleGaussian supports instant stylization after scene-specific feature training \citep{stylegaussian2024}; SGSST uses multi-scale Gram matching \citep{sgsst2025}; StylizedGS introduces depth-based geometry regularization \citep{stylizedgs2025}; Multi-StyleGS supports semantic regional stylization \citep{multistylegs2025}; and WaSt-3D transfers geometric features through a Wasserstein objective \citep{wast3d2025}. Although their adaptation requirements differ, these approaches involve scene-specific fitting. General feed-forward methods reduce this overhead: A$^{3}$GS combines graph-based scene encoding with AdaIN \citep{a3gs2025}. StyleLift3D instead separates 2D style generation from 3D propagation. It accepts multi-view guidance from replaceable stylizers and transfers spatially varying style evidence into an existing Gaussian scene through geometric alignment and local attention, supporting appearance and geometry updates without scene-specific optimization.

\subsection{3D Stylized Reconstruction}
\label{sec:rw-stylized-reconstruction}

3D Stylized reconstruction predicts a stylized representation from images and style conditions without an existing 3D asset. Its foundations include VGGT for multi-view geometry estimation \citep{vggt2025}, pixelSplat for image-pair Gaussian prediction \citep{pixelsplat2024}, MVSplat for cost-volume-based reconstruction \citep{mvsplat2024}, and AnySplat for reconstruction from unconstrained images \citep{anysplat2025}. Building on image-to-3D prediction, Stylos generates stylized Gaussian scenes from pose-free images and reference styles without per-scene optimization \citep{stylos2025}, while AnyStyle incorporates image or text conditions for multi-modal reconstruction \citep{anystyle2026}. These methods jointly construct and stylize scenes from images.
\section{Method}
\label{sec:method}

\begin{figure*}[t]
  \centering
  \includegraphics[
    width=\linewidth,
    trim={10mm 5mm 10mm 10mm}, 
  ]{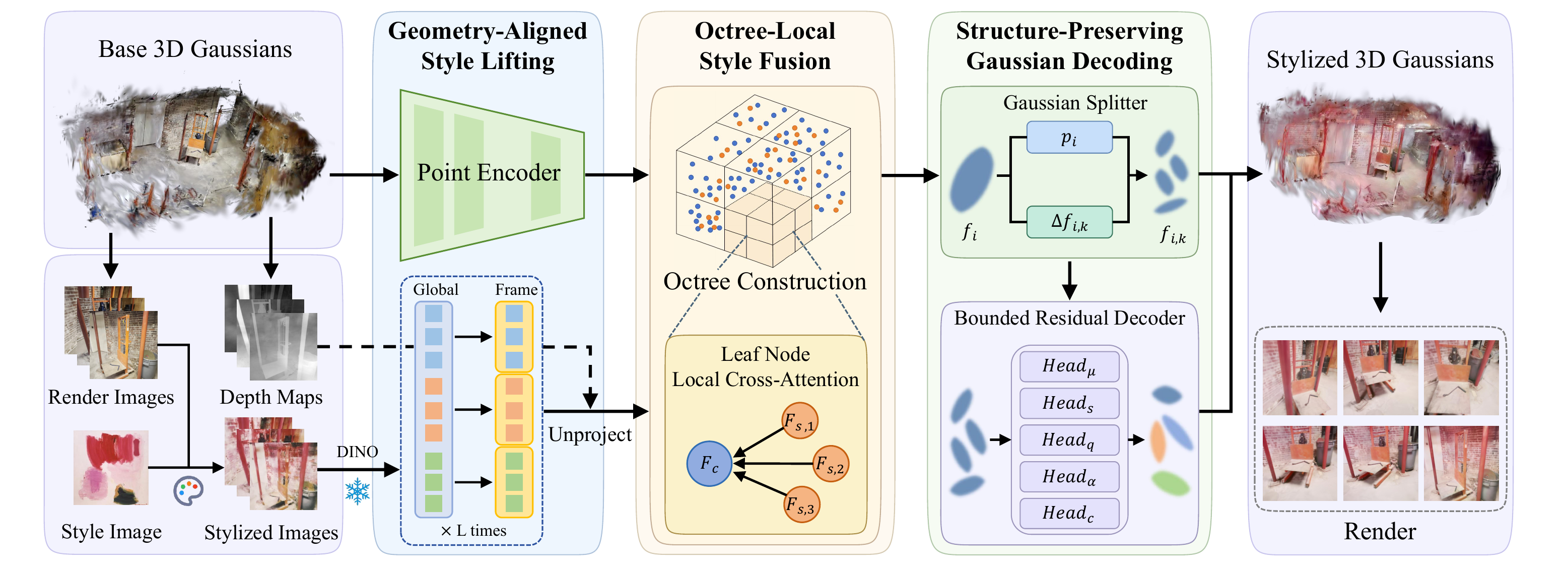}
  \caption{Overview of StyleLift3D. The base 3DGS is encoded into content tokens, while independently stylized views are lifted with depth into the same 3D space. Gaussian content and lifted style features within each octree leaf are fused and decoded into a stylized Gaussian scene.}
  \label{fig:pipeline}
\end{figure*}

StyleLift3D transfers the outputs of a pluggable and modular 2D stylizer to an input 3DGS scene in a single forward pass. As illustrated in Figure~\ref{fig:pipeline}, the input Gaussians and independently stylized views are first embedded in a shared 3D coordinate fram. Geometry-aligned lifting anchors multi-view style features to the input geometry, octree-local fusion establishes spatial correspondence between style voxels and Gaussian tokens, and structure-preserving decoding converts the fused tokens into bounded residual updates. The resulting Gaussians form one coherent stylized scene and can be rendered from arbitrary viewpoints without per-scene optimization.

\subsection{Problem Formulation}
\label{sec:method-formulation}

Let $G_c$ denote the input 3DGS scene. We render it from $V$ calibrated viewpoints and independently stylize the rendered images with a pluggable 2D stylizer, obtaining style views $\tilde{I}_v$ together with content depth $D_v$, camera intrinsics $K_v$, and poses $P_v$. StyleLift3D learns the scene-general and feed-forward mapping as follows:
\begin{equation}
G_s=\Phi_{\theta}\!\left(G_c,\{(\tilde{I}_v,D_v,K_v,P_v)\}_{v=1}^{V}\right),
\label{eq:feedforward}
\end{equation}
where $G_s$ is the stylized Gaussian scene and $\theta$ is shared across scenes and styles. The mapping updates $G_c$ in a single forward pass rather than optimizing per scene or reconstructing geometry from inconsistent style views.

\subsection{Geometry-Aligned Style Lifting}
\label{sec:method-style}

Independently stylized views are rich in appearance but lack cross-view consistency, making their 2D features ambiguous supervision for unordered Gaussian primitives. Feed-forward reconstruction methods such as pixelSplat \citep{pixelsplat2024}, MVSplat \citep{mvsplat2024}, and ReSplat \citep{resplat2026} demonstrate that image features can be lifted into a 3D Gaussian representation. Inspired by this paradigm, we use the input 3DGS as a fixed geometric anchor and lift only the style evidence, rather than reconstructing a new scene. We implement this idea with \textbf{Geometry-Aligned Style Lifting (GASL)}, which contains a 3D content branch and a 2D style branch.

\noindent\textbf{3D content branch.} 
A pointwise encoder maps each input Gaussian and its attributes to a content token while retaining the Gaussian center as its coordinate:
\begin{equation}
f_i^{c}=E_c(\mu_i,s_i,q_i,\alpha_i,c_i),
\qquad \mathcal{F}^{c}=\{(f_i^{c},\mu_i)\}_{i=1}^{N}.
\label{eq:content-feature}
\end{equation}
Here, $i\in\{1,\ldots,N\}$ indexes the input Gaussians. $E_c$ is the pointwise encoder, $f_i^{c}\in\mathbb{R}^{d}$ is its $d$-dimensional content token, and $\mathcal{F}^{c}$ is the set of content-token--center pairs. We implement $E_c$ as a three-layer MLP. Although point-transformer designs have been explored for Gaussian modeling \citep{splatformer2025}, we do not adopt PTv3 \citep{ptv3} because its memory consumption is prohibitive: in our setting, it cannot scale to 3DGS scenes containing more than one million Gaussians. We therefore defer spatial interaction to the subsequent local fusion module.

\noindent\textbf{2D style branch.} 
We first employ the frozen DINOv2 encoder \(E_{\mathrm{DINO}}\) \citep{dinov2} to extract a dense feature map \(F_v^{\mathrm{DINO}}=E_{\mathrm{DINO}}(\tilde I_v)\) from each individual style view \(\tilde I_v\). We then aggregate these per-view feature maps globally across all style views and lift the resulting representations into the input 3DGS coordinate frame:
\begin{equation}
\begin{aligned}
\{\bar F_v^{s}\}_{v}
&= \operatorname{GlobalSelfAttn}
\!\left(\{F_v^{\mathrm{DINO}}\}_{v}\right),\\
\mathcal{F}^{s}
&= \operatorname{Unproject}\!\left(
\{(\bar F_v^{s},D_v)\}_{v}
\right).
\end{aligned}
\label{eq:style-feature}
\end{equation}
Here, \(v\in\{1,\ldots,V\}\) indexes the style views under consideration in this stage. Specifically, the operator \(\operatorname{GlobalSelfAttn}\) denotes a trainable six-layer global self-attention module following VGGT \citep{vggt2025}: its layers alternate between within-view attention and cross-view attention, and ultimately output the enhanced feature map \(\bar F_v^{s}\) for each style view. In addition, the operator \(\operatorname{Unproject}\) renders the depth map \(D_v\) from the input 3DGS via alpha blending and then directly unprojects the corresponding features into 3D style tokens using the known camera calibration. After this operation, the resulting set \(\mathcal{F}^{s}=\{(f_j^{s},x_j)\}_{j=1}^{M}\) contains \(M\) style tokens, where \(f_j^{s}\in\mathbb{R}^{d}\) is the \(j\)-th style token and \(x_j\in\mathbb{R}^{3}\) is its associated 3D position. Thus, GASL outputs the token sets \(\mathcal{F}^{c}\) and \(\mathcal{F}^{s}\), thereby jointly and effectively providing a final consistent representation for the subsequent local style fusion.

\subsection{Octree-Local Style Fusion}
\label{sec:method-attention}

In this work, the central challenge is to establish spatial correspondence between two irregular token sets without sacrificing scalability, particularly when the number of tokens grows to millions. Global interaction couples every Gaussian token with every style token, incurring an \(O(NM)\) cost and potentially allowing style evidence to leak across unrelated regions. ReSplat avoids global interaction through kNN attention \citep{resplat2026}; however, retrieving and materializing neighbors for every query still remains memory-intensive for million-scale Gaussian scenes and can thereby limit practical deployment. Moreover, a fixed neighborhood size is insensitive to spatial density, since a single \(k\) cannot adequately reflect local variation: it may cross object boundaries in sparse regions, potentially causing semantically inappropriate fusion, while unintentionally discarding relevant evidence in dense regions. To address these issues, we therefore introduce \textbf{Octree-Local Style Fusion (OLSF)}, which organizes both token sets into a shared, density-adaptive spatial hierarchy and restricts interaction to spatially co-located tokens, thereby preserving locality while maintaining scalability.

Let $\Omega_0$ be the axis-aligned bounding box enclosing all Gaussian centers $\{\mu_i\}_{i=1}^{N}$ and lifted style positions $\{x_j\}_{j=1}^{M}$. For a node region $\Omega_l$, we count its content and style tokens as $n_l^c$ and $n_l^s$, respectively, and recursively construct the octree \citep{octnet2017} as:
\begin{equation}
\begin{aligned}
n_l^c
&=\sum_{i=1}^{N}\mathbf{1}[\mu_i\in\Omega_l], \,\,\,\,\,\,
n_l^s=\sum_{j=1}^{M}\mathbf{1}[x_j\in\Omega_l],\\[2pt]
\mathcal{O}(\Omega_l)
&=
\begin{cases}
\{\Omega_l\},
& \displaystyle
\max\!\left\{\frac{n_l^c}{\tau_c},\frac{n_l^s}{\tau_s}\right\}\leq 1,\\[7pt]
\displaystyle\bigcup_{b\in\{0,1\}^{3}}\mathcal{O}(\Omega_{l,b}),
& \text{otherwise}.
\end{cases}
\end{aligned}
\label{eq:octree-partition}
\end{equation}
where $\mathbf{1}[\cdot]$ is the indicator function, $\tau_c$ and $\tau_s$ are the leaf capacities, and $\{\Omega_{l,b}\}_{b\in\{0,1\}^{3}}$ are the eight child regions obtained by bisecting $\Omega_l$ along all three spatial axes. This recursion yields the leaf set $\mathcal{L}(\mathcal{O})$. For each $\Omega_l\in\mathcal{L}(\mathcal{O})$, we stack its content and style tokens row-wise into $F_l^c\in\mathbb{R}^{n_l^c\times d}$ and $F_l^s\in\mathbb{R}^{n_l^s\times d}$, respectively. Their local cross-attention is explicitly defined as:
\begin{equation}
\widetilde F_l^c
=F_l^c+\operatorname{CrossAtt}\!\left(F_l^c,F_l^s\right),
\qquad \Omega_l\in\mathcal{L}(\mathcal{O}).
\label{eq:local-crossattn}
\end{equation}
Here, $\operatorname{CrossAtt}(F_l^c,F_l^s)$ fuses the content tokens with the style tokens from the same leaf, and the resulting style signal is added residually to the corresponding content tokens. If a content leaf contains no valid style token, we use the nearest occupied style leaf. The rows of $\widetilde F_l^c$ are finally restored to the original Gaussian order, yielding $\{\tilde f_i^c\}_{i=1}^{N}$. Because each content token interacts with at most $\tau_s$ style tokens, OLSF significantly reduces the interaction cost to $O(N\tau_s)$ while preserving geometry-aligned locality.

\subsection{Structure-Preserving Gaussian Decoding}
\label{sec:method-decoding}

The fused tokens must be faithfully converted into expressive Gaussian parameters without compromising the geometry that anchors multi-view consistency. A fixed set of primitives may be insufficient for fine geometric or textural patterns, while unconstrained parameter prediction may distort the underlying scene. We therefore introduce \textbf{Structure-Preserving Gaussian Decoding (SPGD)}, comprising two complementary components: adaptive Gaussian splitting expands the representation only where additional representational capacity is required, and bounded residual decoding translates the resulting tokens into constrained local updates around the input Gaussians.

\noindent\textbf{Adaptive Gaussian splitting.} 
We first predict whether Gaussian $i$ should be expanded, together with bounded offsets for its potential children:
\begin{equation}
\begin{aligned}
p_i &= \operatorname{gumbel\text{-}sigmoid}
       \bigl(H_{\mathrm{split}}(\tilde f_i^c);\tau\bigr),\\
\Delta\mu_{i,k} &= \rho\,\tanh H_{\mathrm{off}}^{k}(\tilde f_i^c),
       \quad k=1,\ldots,K.
\end{aligned}
\label{eq:dynamic-splitting}
\end{equation}
Here, $H_{\mathrm{split}}$ predicts the scalar split logit, $p_i\in[0,1]$ is the differentiable splitting gate, and $\tau$ is its temperature parameter. The head $H_{\mathrm{off}}^{k}$ predicts the offset $\Delta\mu_{i,k}\in\mathbb{R}^{3}$ of child $k$, whose magnitude is bounded by $\rho$. When activated, the gate allocates $K$ child Gaussians that inherit the fused token and attributes of their parent.

\noindent\textbf{Bounded residual decoding.} 
After determining the adaptive representation, a pointwise decoder $D$ maps the fused content token and original center to a latent code, $h_i=D(\tilde f_i^{c},\mu_i)$. Parameter-specific heads then produce the stylized Gaussian parameters as follows:
\begin{equation}
\begin{aligned}
c_i^s &= c_i + H_c(h_i),\\
\mu_i^s &= \mu_i + \beta d\,\tanh H_{\mu}(h_i),\\
\log s_i^s &= \log s_i + \gamma\,\tanh H_s(h_i),\\
q_i^s &= \operatorname{norm}\!\bigl(q_i+H_q(h_i)\bigr),\\
\alpha_i^s &= \operatorname{clip}\!\bigl(\alpha_i+H_{\alpha}(h_i),\,0,\,1\bigr).
\end{aligned}
\label{eq:gaussian-residuals}
\end{equation}
where the superscript $s$ denotes stylized parameters and $H_c$, $H_{\mu}$, $H_s$, $H_q$, and $H_{\alpha}$ are the appearance, position, scale, rotation, and opacity heads, respectively. All prediction heads denoted by $H$, including the splitting and offset heads, are implemented as lightweight single-layer MLPs. The scalar $d$ is the input-scene diagonal, while $\beta$ and $\gamma$ bound the position and log-scale residuals. The operators $\operatorname{norm}(\cdot)$ and $\operatorname{clip}(\cdot,0,1)$ enforce a unit rotation quaternion and valid opacity values, respectively. A split child is centered at $\mu_{i,k}^s=\mu_i^s+\Delta\mu_{i,k}$ and inherits the remaining decoded parameters of its parent. All residual heads are zero-initialized, so SPGD begins as an identity mapping and learns only bounded deviations from the input 3DGS.

\subsection{Training Objective}
\label{sec:method-training}

Following the established supervision used in Stylos and G-Style \citep{stylos2025,gstyle2024}, we render the stylized scene as $\hat I_v=\mathcal{R}(G_s,P_v)$ and supervise it with the corresponding stylized view $\tilde I_v$. The overall objective is:
\begin{equation}
\mathcal{L}
=\mathcal{L}_{\mathrm{rec}}
+\lambda_{\mathrm{style}}\mathcal{L}_{\mathrm{style}}.
\label{eq:total-loss}
\end{equation}

\noindent\textbf{Reconstruction and style losses.} 
We instantiate the two standard objectives as:
\begin{equation}
\begin{aligned}
\mathcal{L}_{\mathrm{rec}}
&=\frac{1}{V}\sum_{v=1}^{V}\!\left(
\lambda_1\lVert\hat I_v-\tilde I_v\rVert_1
+\lambda_2\lVert\hat I_v-\tilde I_v\rVert_2^2\right),\\
\mathcal{L}_{\mathrm{style}}
&=\lambda_{\mathrm{nnfm}}\mathcal{L}_{\mathrm{NNFM}}
+\lambda_{\mathrm{content}}\mathcal{L}_{\mathrm{VGG}}
+\lambda_{\mathrm{tv}}\mathcal{L}_{\mathrm{TV}}.
\end{aligned}
\label{eq:rec-style-losses}
\end{equation}
Here, $\lambda_1$ and $\lambda_2$ weight the pixel-wise $\mathcal{L}_1$ and $\mathcal{L}_2$ reconstruction terms. We use the NNFM loss \citep{arf2022,gstyle2024}, VGG content loss \citep{johnson2016,stylos2025,gstyle2024}, and total-variation loss \citep{stylos2025,gstyle2024}, weighted by $\lambda_{\mathrm{nnfm}}$, $\lambda_{\mathrm{content}}$, and $\lambda_{\mathrm{tv}}$, respectively. $\lambda_{\mathrm{style}}$ controls the overall style contribution.
\section{Experiments}
\label{sec:experiments}

\begin{table*}[t] 
  \centering
  \caption{
  Content fidelity and stylization quality on the Tanks and Temples datasets, evaluated using LPIPS,
  grayscale LPIPS (Gray), PSNR (dB), and NNFM. StyleLift3D reports the arithmetic mean of the three guidance-specific scores for each metric. The individual guidance-specific results are provided in the supplementary material.
  }
  \label{tab:geometry}
  \footnotesize
  \setlength{\tabcolsep}{1.5pt}
  
  \begin{tabularx}{\textwidth}{l *{12}{C}}
    
    \toprule
    \multirow{2}{*}{\textbf{Method}}
      & \multicolumn{4}{c}{\textbf{Train}}
      & \multicolumn{4}{c}{\textbf{Truck}}
      & \multicolumn{4}{c}{\textbf{M60}} \\
    \cmidrule(lr){2-5}
    \cmidrule(lr){6-9}
    \cmidrule(l){10-13}
    & \textbf{LPIPS}$\downarrow$ & \textbf{Gray}$\downarrow$ & \textbf{PSNR}$\uparrow$ & \textbf{NNFM}$\downarrow$
    & \textbf{LPIPS}$\downarrow$ & \textbf{Gray}$\downarrow$ & \textbf{PSNR}$\uparrow$ & \textbf{NNFM}$\downarrow$
    & \textbf{LPIPS}$\downarrow$ & \textbf{Gray}$\downarrow$ & \textbf{PSNR}$\uparrow$ & \textbf{NNFM}$\downarrow$ \\
    
    \midrule
    \rowcolor{optcolor} StyleGaussian & \textbf{0.479} & \textbf{0.385} & \underline{9.725} & 0.4750 & 0.497 & \underline{0.339} & 12.100 & 0.4722 & \underline{0.495} & \underline{0.330} & 12.099 & 0.4709 \\
    \rowcolor{ffcolor} Styl3R & 0.667 & 0.593 & 9.418 & \textbf{0.4236} & \underline{0.477} & 0.373 & \underline{13.291} & \underline{0.4205} & 0.562 & 0.439 & \underline{12.198} & \textbf{0.4174} \\
    \rowcolor{ffcolor} Stylos & 0.659 & 0.583 & 8.522 & \underline{0.4369} & 0.592 & 0.464 & 10.312 & \textbf{0.4177} & 0.527 & 0.389 & 11.059 & \underline{0.4293} \\
    \rowcolor{ffcolor} AnyStyle & 0.680 & 0.603 & 8.316 & 0.4397 & 0.531 & 0.395 & 11.057 & 0.4352 & 0.571 & 0.433 & 11.263 & 0.4367 \\
    \rowcolor{ourscolor} \textbf{StyleLift3D} & \underline{0.522} & \underline{0.446} & \textbf{12.730} & 0.4690 & \textbf{0.359} & \textbf{0.243} & \textbf{14.955} & 0.4605 & \textbf{0.357} & \textbf{0.287} & \textbf{16.088} & 0.4615 \\

    \midrule
    \multirow{2}{*}{}
      & \multicolumn{4}{c}{\textbf{Ballroom}}
      & \multicolumn{4}{c}{\textbf{Museum}}
      & \multicolumn{4}{c}{\textbf{Palace}} \\
    \cmidrule(lr){2-5}
    \cmidrule(lr){6-9}
    \cmidrule(l){10-13}
    & \textbf{LPIPS}$\downarrow$ & \textbf{Gray}$\downarrow$ & \textbf{PSNR}$\uparrow$ & \textbf{NNFM}$\downarrow$
    & \textbf{LPIPS}$\downarrow$ & \textbf{Gray}$\downarrow$ & \textbf{PSNR}$\uparrow$ & \textbf{NNFM}$\downarrow$
    & \textbf{LPIPS}$\downarrow$ & \textbf{Gray}$\downarrow$ & \textbf{PSNR}$\uparrow$ & \textbf{NNFM}$\downarrow$ \\
    
    \midrule
    \rowcolor{optcolor} StyleGaussian & \underline{0.436} & \underline{0.352} & 10.419 & 0.4735 & \underline{0.494} & \underline{0.401} & 10.830 & 0.4644 & \underline{0.493} & \underline{0.321} & 10.530 & 0.4645 \\
    \rowcolor{ffcolor} Styl3R & 0.472 & 0.398 & \textbf{13.454} & \underline{0.4379} & 0.644 & 0.581 & 11.217 & \underline{0.4296} & 0.512 & 0.433 & \underline{11.422} & \textbf{0.4156} \\
    \rowcolor{ffcolor} Stylos & 0.616 & 0.546 & 8.346 & \textbf{0.4238} & 0.563 & 0.484 & 10.618 & \textbf{0.4192} & 0.570 & 0.468 & 10.073 & \underline{0.4282} \\
    \rowcolor{ffcolor} AnyStyle & 0.553 & 0.494 & 8.348 & 0.4439 & 0.529 & 0.461 & \underline{11.507} & 0.4312 & 0.538 & 0.453 & 9.961 & 0.4395 \\
    \rowcolor{ourscolor} \textbf{StyleLift3D} & \textbf{0.351} & \textbf{0.280} & \underline{13.197} & 0.4733 & \textbf{0.335} & \textbf{0.248} & \textbf{15.221} & 0.4633 & \textbf{0.336} & \textbf{0.227} & \textbf{14.367} & 0.4550 \\

    \bottomrule
  \end{tabularx}
\end{table*}

\begin{table*}[t]
  \centering
  \caption{User study results (mean $\pm$ sample standard deviation across 25 participants). \textbf{Bold} and \underline{underline} indicate the best and second-best results, respectively. Each stylization method category is visualized with a distinct color.}
  \label{tab:user-study}
  \footnotesize
  \setlength{\abovecaptionskip}{.5em}
  \begin{tabularx}{\linewidth}{l*{4}{>{\centering\arraybackslash}X}}
    \toprule
    \textbf{Method} & \shortstack{\textbf{Style}\\\textbf{Consistency}} & \shortstack{\textbf{Content}\\\textbf{Preservation}} & \shortstack{\textbf{Visual}\\\textbf{Naturalness}} & \textbf{Total} \\
    \midrule
    \rowcolor{optcolor}
    StyleGaussian & $3.264 \pm 0.450$ & $3.496 \pm 0.490$ & $2.960 \pm 0.603$ & $9.720$ \\
    \rowcolor{ffcolor}
    Styl3R & $3.600 \pm 0.589$ & $2.944 \pm 0.478$ & $3.176 \pm 0.540$ & $9.720$ \\
    \rowcolor{ffcolor}
    Stylos & $\underline{3.704} \pm 0.627$ & $2.728 \pm 0.506$ & $2.936 \pm 0.594$ & $9.368$ \\
    \rowcolor{ffcolor}
    AnyStyle & $\mathbf{3.784} \pm 0.680$ & $\underline{3.632} \pm 0.528$ & $\underline{3.472} \pm 0.472$ & $\underline{10.888}$ \\
    \rowcolor{ourscolor}
    \textbf{StyleLift3D} & $3.592 \pm 0.740$ & $\mathbf{4.520} \pm 0.486$ & $\mathbf{4.288} \pm 0.469$ & $\mathbf{12.400}$ \\
    \bottomrule
  \end{tabularx}
\end{table*}

\noindent\textbf{Datasets.} 
For training, we construct a 9K-scale dataset from 100 DL3DV scenes \citep{dl3dv2024}, each stylized by three stylizers using 30 distinct WikiArt style images \citep{wikiart}.
For testing, We conduct both quantitative and qualitative evaluations on 15 held-out scenes drawn from Tanks and Temples (TnT) \citep{tnt2017}, Mip-NeRF360 \citep{mipnerf3602022}, and DL3DV-10K. In addition to evaluating on the 30 training style images, we use 20 additional WikiArt style images for unseen-style evaluation, with no overlap with the training styles. Each scene is represented by an existing 3DGS reconstruction \citep{kerbl2023} and rendered multi-view observations. Further details on the dataset are provided in the supplementary materials.

\stepcounter{footnote}\footnotetext{A$^{3}$GS was not included as a baseline because, at the time of submission, no publicly available code or weights for A$^{3}$GS could be found.}

\noindent\textbf{Baselines.} 
Our baselines cover the two tasks distinguished in Section~\ref{sec:introduction}. For \emph{3D Style Transfer}, StyleGaussian~\citep{stylegaussian2024} stylizes an existing Gaussian scene and can switch reference styles after scene-specific training. For \emph{3D Stylized Reconstruction}, we evaluate Styl3R~\citep{styl3r2026}, Stylos~\citep{stylos2025}, and AnyStyle~\citep{anystyle2026}. These methods predict stylized Gaussians from content views conditioned on a separate style reference image. StyleLift3D belongs to the first category. It edits an existing 3DGS scene using multi-view guidance generated by AttenST~\citep{attenst2025}, StyleSSP~\citep{stylessp2025}, or StyleGallery~\citep{stylegallery2026}. Table~\ref{tab:geometry} averages the scores across these three guidance generators. The supplementary materials report results for each generator and provide training details.

\subsection{Quantitative Comparison}
\label{sec:exp-quantitative}

We evaluate methods along the follow axes: content fidelity, view consistency, style matching, and human preference.

\noindent\textbf{Content fidelity.} 
Following \citet{stylegaussian2024}, we compare each stylized view with the unstylized scene rendered at the same camera pose using LPIPS~\citep{lpips2018}, grayscale LPIPS, and PSNR. As shown in Table~\ref{tab:geometry}, StyleLift3D achieves the best or second-best results across all evaluated scenes and metrics. These results support StyleLift3D's ability to preserve the original scene structure while integrating style cues from view-inconsistent 2D stylizations.

\noindent\textbf{View consistency.} 
Following prior work \citep{stylos2025}, we test warp-based LPIPS and RMSE over short-range and long-range view pairs as a measure of multi-view consistency. However, after careful consideration and extensive experiments, we find that these metrics do not serve as good proxies for evaluating view consistency in the stylized domain. Detailed numerical results and more discussion are provided in the supplementary materials.

\begin{figure*}[t]
  \centering
  \includegraphics[
    width=\textwidth,
    trim={0pt 5mm 0pt 5mm},
  ]{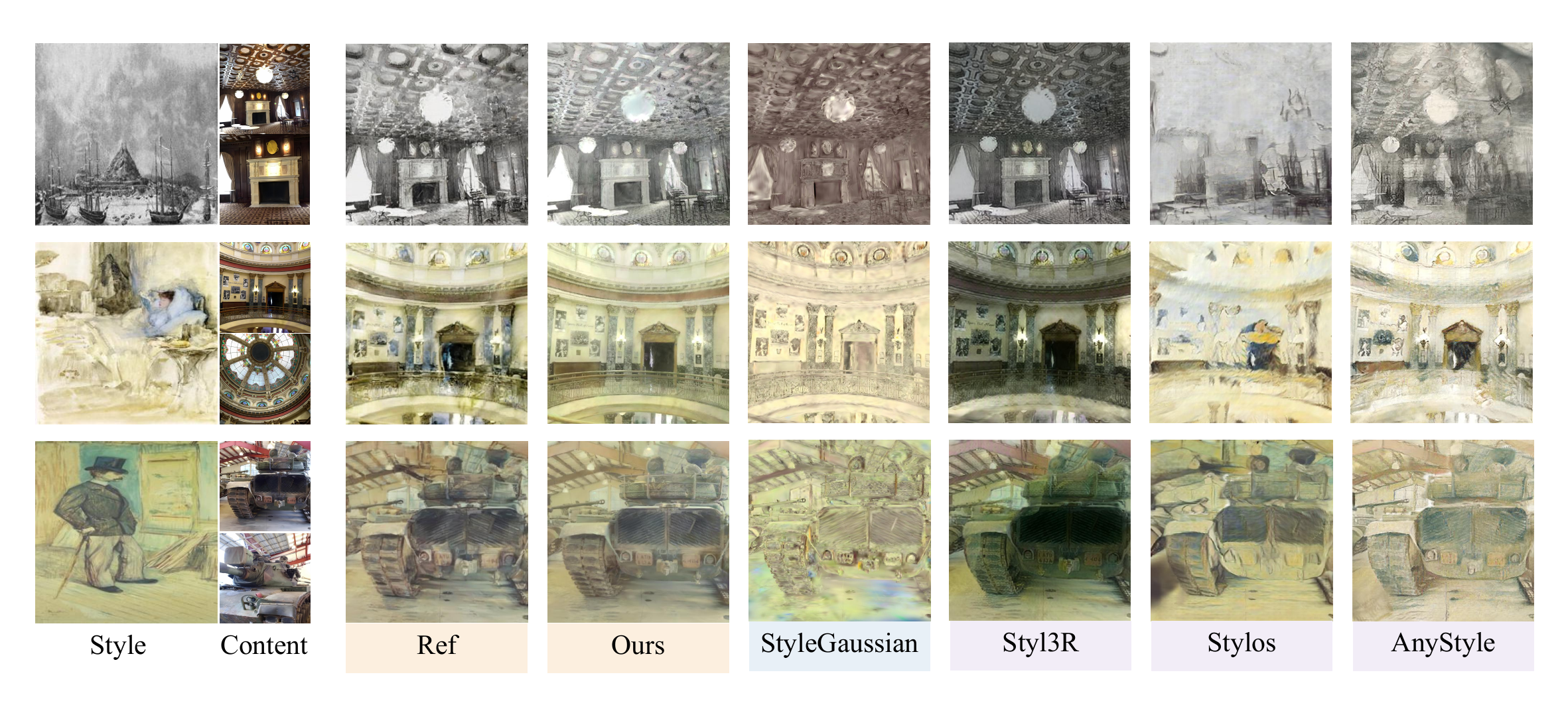}
  \caption{Visual comparison between our method and existing 3D stylization methods.}
  \label{fig:comparison}
\end{figure*}

\noindent\textbf{Style matching.} 
NNFM~\citep{arf2022} measures the average cosine distance from each local VGG feature to its nearest style-reference neighbor. For \emph{3D Style Transfer}, StyleLift3D achieves a lower NNFM than StyleGaussian in all scenes. For \emph{3D Stylized Reconstruction}, three methods achieve lower mean NNFM. This result is consistent with the content--style trade-off. StyleLift3D anchors its edits to the input Gaussians and bounds their geometric updates, whereas reconstruction methods predict Gaussians jointly from content views and a style reference. 

\noindent\textbf{Human preference.} 
We conduct a user study with 25 participants, who rate randomly ordered results on style consistency, content preservation, and visual naturalness using a 5-point scale \citep{a3gs2025}. Table~\ref{tab:user-study} reports the MOS along with their standard deviations. StyleLift3D achieves the highest scores for content preservation, visual naturalness and the highest summed score. Although its style consistency score is slightly lower than those of Stylos and AnyStyle, while remaining close to that of Styl3R, these results suggest a favorable balance between style consistency and the preservation of coherent, natural-looking scene content. Further study details are provided in the supplementary materials.

\subsection{Qualitative Comparison}
\label{sec:exp-qualitative}
Figure~\ref{fig:comparison} presents qualitative comparisons across three scenes between StyleGaussian \citep{stylegaussian2024}, Styl3R \citep{styl3r2026}, Stylos \citep{stylos2025}, AnyStyle \citep{anystyle2026} and our method. Here, Ref denotes the 2D reference generated by AttenST \citep{attenst2025} to guide our method.

The results reflect the methods' different design choices. StyleGaussian modifies the appearance of existing Gaussians while keeping their geometry fixed. Stylos and AnyStyle predict stylized 3D Gaussians from one or more unposed content images and a separate style reference image. In contrast, StyleLift3D directly stylizes an existing 3DGS scene by fusing style and content features in a shared 3D space. Its bounded residual updates (Section~\ref{sec:method-decoding}) help preserve sharp scene boundaries while accommodating brushstroke effects. By anchoring stylization to the input geometry and integrating multi-view guidance into a unified 3D representation, StyleLift3D combines expressive stylization with structural preservation and supports coherent rendering across viewpoints. Additional qualitative results are provided in the supplementary materials.

\subsection{Ablation Study}
\label{sec:exp-ablation}

\begin{table}[t]
  \centering
  \caption{Ablation study. We compare the full model with variants that replace
    octree-local style fusion with kNN fusion, disable dynamic Gaussian
    splitting, or remove residual geometry updates.}
  \label{tab:ablation}
  \small
  \begin{tabular*}{\linewidth}{@{\extracolsep{\fill}}lccc@{}}
    \toprule
    \textbf{Variant} & \textbf{LPIPS}$\downarrow$ & \textbf{Gray}$\downarrow$
      & \textbf{PSNR}$\uparrow$ \\
    \midrule
    Full model            & 0.228 & 0.148 & 19.010 \\
    kNN fusion            & 0.176 & 0.099 & 19.742 \\
    w/o dynamic splitter  & 0.242 & 0.178 & 18.792 \\
    w/o geometry residual & 0.222 & 0.163 & 18.898 \\
    \bottomrule
  \end{tabular*}
\end{table}

\begin{figure*}[t]
  \centering
  \includegraphics[
    width=\linewidth,
    trim={0pt 5mm 0pt 0pt}, 
  ]{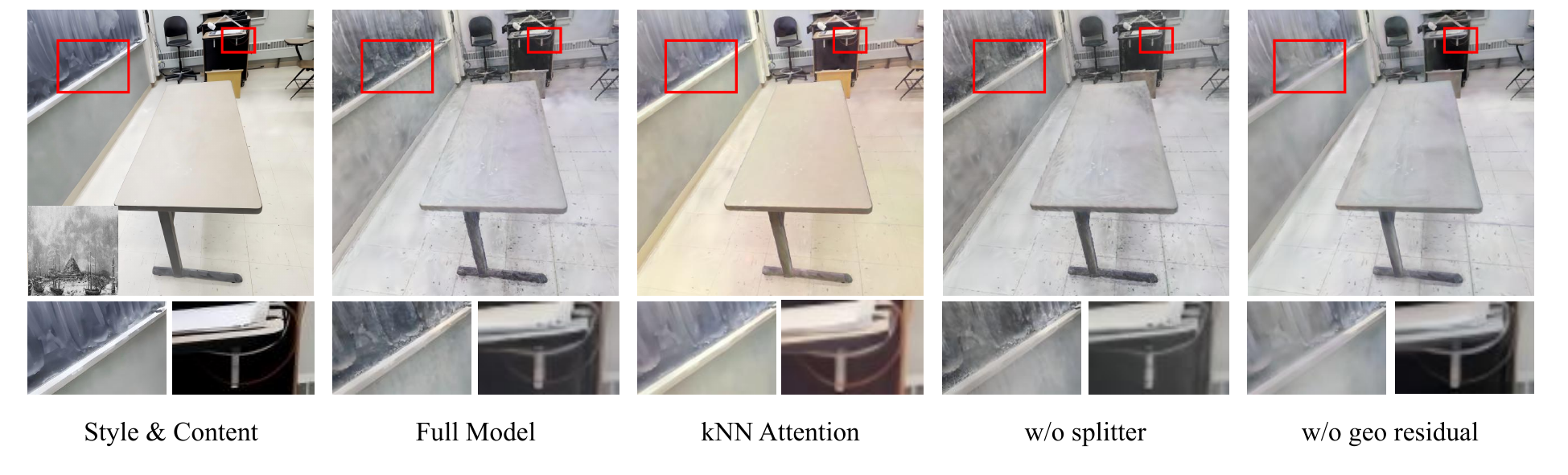}
  \caption{Qualitative ablations. From left to right: style/content references, full model, kNN attention, w/o splitter, and w/o geo residual. Under the same training-time budget, kNN yields weak stylization. Removing the splitter degrades structure and fine details, while removing geometry residuals blurs edges and reduces surface detail.}
  \label{fig:ablation}
\end{figure*}

\begin{figure*}[t]
  \centering
  \includegraphics[
    width=\textwidth,
  ]{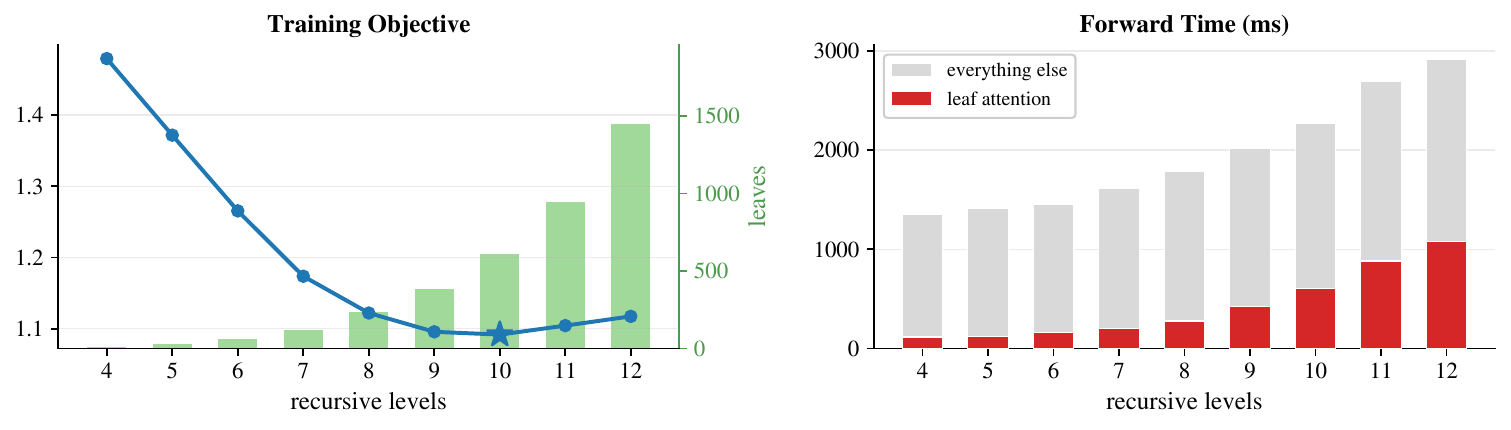}
  \caption{Leaf granularity of the octree partition.}
  \label{fig:ablation_leaf}
\end{figure*}

We ablate the three components and one hyperparameter of StyleLift3D on 50 scenes with 45 style
cases each. Results are shown in
Figure~\ref{fig:ablation}, Figure~\ref{fig:ablation_leaf} and Table~\ref{tab:ablation}.

\noindent\textbf{Octree-local style fusion.}
We ablate it by replacing the fusion rule and varying octree granularity. (1) \emph{Exact kNN under a fixed training-time budget.} Our kNN implementation recomputes exact neighbors for each content token on every fusion pass because the lifted style voxel cloud changes during training. Even nearby queries with overlapping neighborhoods gather their own voxel features for cross-attention. The implementation processes these neighborhoods in chunks and uses gradient checkpointing to limit memory use, which adds recomputation during backpropagation. Octree fusion instead lets queries in the same leaf attend to a shared set of style voxels. Given the cost of training exact kNN, we train it under the same wall-clock budget as the other ablation models and compare the resulting checkpoints. The kNN examples in Figure~\ref{fig:ablation} show relatively weak stylization, consistent with their favorable scores on metrics that reward similarity to the original content. This comparison describes the outputs attainable in the allotted time. Differences in training exposure preclude a ranking of fusion quality at convergence. (2) \emph{Leaf granularity.} The maximum octree depth controls the spatial extent of local style fusion. Increasing the depth cap from 4 to 10 lowers the objective from $1.4794$ to $1.0917$, before it rises to $1.1043$ and $1.1173$ at depths 11 and 12, respectively. Although a depth of 10 yields the lowest objective, it requires approximately $1.3\times$ the forward-pass time of depth 8. We therefore adopt 8 as the default setting.

\noindent\textbf{Dynamic splitter.}
Disabling adaptive splitting fixes the primitive count and limits local representational capacity. With geometry residuals still active, displaced Gaussians can leave gaps, degrading thin structures and fine stroke details (Figure~\ref{fig:ablation}, w/o splitter). All metrics worsen relative to the full model 
, highlighting the role of adaptive splitting in preserving structure during stylization.

\noindent\textbf{Geometry residuals.}
Removing bounded position and scale residuals restricts geometric adaptation, blurring edges and reducing surface detail, particularly in the flat region of the left example (Figure~\ref{fig:ablation}, w/o geo residual). 
Although LPIPS improves slightly, Gray and PSNR worsen. 
Together with the visual results, this suggests that geometry residuals primarily benefit local structural fidelity.
\section{Conclusion}
\label{sec:conclusion}
We presented StyleLift3D, a plug-and-play feed-forward framework that directly stylizes existing 3DGS scenes. Geometry-aligned style lifting, octree-local fusion, and structure-preserving decoding integrate inconsistent multi-view style cues into a coherent 3D representation in a single forward pass, without per-scene optimization or reconstruction from stylized views. Extensive experiments consistently show strong style fidelity, multi-view consistency, efficiency, and generalization, with human preference clearly favoring its balance between content preservation and naturalness. Ablations further support our design choices and reveal a quality--efficiency trade-off controlled by octree depth. Future work could readily extend StyleLift3D to dynamic scenes and broader style domains.

\clearpage
\section*{LLM Usage Statement}
Large language models (OpenAI Codex) were used strictly as an assistive tool to edit and refine author-produced text and implementation scripts for clarity and readability. All research ideas, hypotheses, methodological designs, claims, and conclusions originated entirely from the authors, who verified all content and take full responsibility for this manuscript.

{
    \small
    \bibliographystyle{ieeenat_fullname}
    \bibliography{main}
}

\clearpage
\maketitlesupplementary
\appendix
\ifdefined\nolinenumbers\nolinenumbers\fi

\raggedbottom
\setlength{\emergencystretch}{1em}

\renewcommand{\thefigure}{S\arabic{figure}}
\renewcommand{\thetable}{S\arabic{table}}
\renewcommand{\theequation}{S\arabic{equation}}
\setcounter{figure}{0}
\setcounter{table}{0}
\setcounter{equation}{0}
\renewcommand{\theHfigure}{supp.\arabic{figure}}
\renewcommand{\theHtable}{supp.\arabic{table}}
\renewcommand{\theHequation}{supp.\arabic{equation}}



\section{Overview}
\label{sec:supp_overview}

This supplementary material is organized as follows:

\begin{itemize}
    \item \textbf{Extended quantitative results} 
    (Section~\ref{sec:supp_quan}): detailed quantitative results for StyleLift3D on individual scenes using guidance from three different 2D stylizers.
    \item \textbf{Extended qualitative results} (Section~\ref{sec:supp_qual}): (1) comparison between our methods and naive optimization method, (2) one scene and camera held fixed while the 2D stylizer, the style reference and the pipeline stage vary, to demonstrate the plug-and-play generalization of StyleLift3D.
    \item \textbf{User study} (Section~\ref{sec:supp_user}): the study design, the questionnaire, and the statistical analysis of human preferences.
    \item \textbf{Training details} (Section~\ref{sec:supp_training}): implementation specifics, architecture choices, loss weights, optimization setup, dataset construction, and reproducibility information.
    \item \textbf{Multi-view consistency} (Section~\ref{sec:supp_consistency}): in-depth analysis of the warping-based consistency metric, its limitations in the stylized domain, and additional supporting evidence.
    \item \textbf{Inference and end-to-end runtime} (Section~\ref{sec:supp_runtime}): runtime comparisons separating 2D guidance generation, 3D inference and output generation, and the time spent initializing the program and loading the model.
    \item \textbf{Limitations and failure cases} (Section~\ref{sec:supp_limitations}): a representative failure case for image-guided stylization, with a discussion of its cause and of the mitigation it suggests.
\end{itemize}

\section{Extended quantitative results}
\label{sec:supp_quan}

Table~\ref{tab:geometry_detail} reports quantitative results for StyleLift3D
on six scenes using guidance from AttenST~\citep{attenst2025}, StyleSSP~\citep{stylessp2025}, and StyleGallery~\citep{stylegallery2026}.
Unlike the metrics reported in the main text, which are averaged across these
three stylizers, this table presents results separately for each
scene--stylizer pair. This breakdown complements the qualitative
comparisons and provides a detailed assessment of StyleLift3D's
effectiveness across scenes and its plug-and-play compatibility with
guidance generated by each of the three 2D stylizers.

\begin{table*}[htbp] 
  \centering
  \caption{
  Content fidelity and stylization quality on Tanks and Temples. We report LPIPS, grayscale LPIPS (Gray) and PSNR (dB) on matched scene--style cases using $256\times256$ evaluation images.
  \textbf{Bold} and \underline{underline} indicate the best and second-best results, respectively. Each stylization method category is visualized with a distinct color.
  }
  \label{tab:geometry_detail}
  \small
  \setlength{\tabcolsep}{2pt}
  
  \begin{tabularx}{\textwidth}{l *{12}{C}}
    
    \toprule
    \multirow{2}{*}{\textbf{Method}}
      & \multicolumn{4}{c}{\textbf{Train}}
      & \multicolumn{4}{c}{\textbf{Truck}}
      & \multicolumn{4}{c}{\textbf{M60}} \\
    \cmidrule(lr){2-5}
    \cmidrule(lr){6-9}
    \cmidrule(l){10-13}
    & \textbf{LPIPS}$\downarrow$ & \textbf{Gray}$\downarrow$ & \textbf{PSNR}$\uparrow$ & \textbf{NNFM}$\downarrow$
    & \textbf{LPIPS}$\downarrow$ & \textbf{Gray}$\downarrow$ & \textbf{PSNR}$\uparrow$ & \textbf{NNFM}$\downarrow$
    & \textbf{LPIPS}$\downarrow$ & \textbf{Gray}$\downarrow$ & \textbf{PSNR}$\uparrow$ & \textbf{NNFM}$\downarrow$ \\
    
    \midrule
    \rowcolor{optcolor} StyleGaussian & 0.479 & \textbf{0.385} & 9.725 & 0.4750 & 0.497 & 0.339 & 12.100 & 0.4722 & 0.495 & 0.330 & 12.099 & 0.4709 \\
    \rowcolor{ffcolor} Styl3R & 0.667 & 0.593 & 9.418 & \textbf{0.4236} & 0.477 & 0.373 & 13.291 & \underline{0.4205} & 0.562 & 0.439 & 12.198 & \textbf{0.4174} \\
    \rowcolor{ffcolor} Stylos & 0.659 & 0.583 & 8.522 & \underline{0.4369} & 0.592 & 0.464 & 10.312 & \textbf{0.4177} & 0.527 & 0.389 & 11.059 & \underline{0.4293} \\
    \rowcolor{ffcolor} AnyStyle & 0.680 & 0.603 & 8.316 & 0.4397 & 0.531 & 0.395 & 11.057 & 0.4352 & 0.571 & 0.433 & 11.263 & 0.4367 \\
    \rowcolor{ourscolor} \textbf{Ours+AttenST} & \textbf{0.463} & 0.393 & \underline{12.867} & 0.4674 & \underline{0.297} & \underline{0.196} & \underline{15.511} & 0.4589 & \underline{0.259} & \underline{0.194} & \underline{17.352} & 0.4595 \\
    \rowcolor{ourscolor} \textbf{Ours+StyleSSP} & 0.634 & 0.559 & 11.837 & 0.4730 & 0.499 & 0.372 & 12.519 & 0.4623 & 0.574 & 0.514 & 13.127 & 0.4613 \\
    \rowcolor{ourscolor} \textbf{Ours+StyleGallery} & \underline{0.471} & \underline{0.386} & \textbf{13.486} & 0.4667 & \textbf{0.280} & \textbf{0.162} & \textbf{16.834} & 0.4602 & \textbf{0.237} & \textbf{0.154} & \textbf{17.786} & 0.4636 \\

    \midrule
    \multirow{2}{*}{}
      & \multicolumn{4}{c}{\textbf{Ballroom}}
      & \multicolumn{4}{c}{\textbf{Museum}}
      & \multicolumn{4}{c}{\textbf{Palace}} \\
    \cmidrule(lr){2-5}
    \cmidrule(lr){6-9}
    \cmidrule(l){10-13}
    & \textbf{LPIPS}$\downarrow$ & \textbf{Gray}$\downarrow$ & \textbf{PSNR}$\uparrow$ & \textbf{NNFM}$\downarrow$
    & \textbf{LPIPS}$\downarrow$ & \textbf{Gray}$\downarrow$ & \textbf{PSNR}$\uparrow$ & \textbf{NNFM}$\downarrow$
    & \textbf{LPIPS}$\downarrow$ & \textbf{Gray}$\downarrow$ & \textbf{PSNR}$\uparrow$ & \textbf{NNFM}$\downarrow$ \\
    
    \midrule
    \rowcolor{optcolor} StyleGaussian & 0.436 & 0.352 & 10.419 & 0.4735 & 0.494 & 0.401 & 10.830 & 0.4644 & 0.493 & 0.321 & 10.530 & 0.4645 \\
    \rowcolor{ffcolor} Styl3R & 0.472 & 0.398 & \underline{13.454} & \underline{0.4379} & 0.644 & 0.581 & 11.217 & \underline{0.4296} & 0.512 & 0.433 & 11.422 & \textbf{0.4156} \\
    \rowcolor{ffcolor} Stylos & 0.616 & 0.546 & 8.346 & \textbf{0.4238} & 0.563 & 0.484 & 10.618 & \textbf{0.4192} & 0.570 & 0.468 & 10.073 & \underline{0.4282} \\
    \rowcolor{ffcolor} AnyStyle & 0.553 & 0.494 & 8.348 & 0.4439 & 0.529 & 0.461 & 11.507 & 0.4312 & 0.538 & 0.453 & 9.961 & 0.4395 \\
    \rowcolor{ourscolor} \textbf{Ours+AttenST} & \textbf{0.301} & \underline{0.251} & 12.844 & 0.4694 & \textbf{0.282} & \underline{0.212} & \underline{15.221} & 0.4608 & \underline{0.274} & \underline{0.197} & \underline{14.992} & 0.4530 \\
    \rowcolor{ourscolor} \textbf{Ours+StyleSSP} & 0.439 & 0.351 & 11.983 & 0.4821 & 0.433 & 0.338 & 13.736 & 0.4657 & 0.475 & 0.334 & 12.530 & 0.4568 \\
    \rowcolor{ourscolor} \textbf{Ours+StyleGallery} & \underline{0.312} & \textbf{0.236} & \textbf{14.763} & 0.4685 & \underline{0.290} & \textbf{0.195} & \textbf{16.706} & 0.4635 & \textbf{0.260} & \textbf{0.151} & \textbf{15.579} & 0.4551 \\

    \bottomrule
  \end{tabularx}
\end{table*}

\section{Extended qualitative results}
\label{sec:supp_qual}
\paragraph{Comparison with direct optimization.}
A straightforward alternative to StyleLift3D is to fit a 3DGS directly to independently stylized views, as discussed in the main paper. We instantiate this baseline on Horse, using the same ten stylized views and style references as our method. We optimize all Gaussian parameters---means, scales, rotations, opacities, and SH coefficients---for $2{,}000$ iterations, allowing geometry to change without the bounded residual parameterization used by our decoder.

\begin{figure*}[tp]
  \centering
  \includegraphics[width=\textwidth]{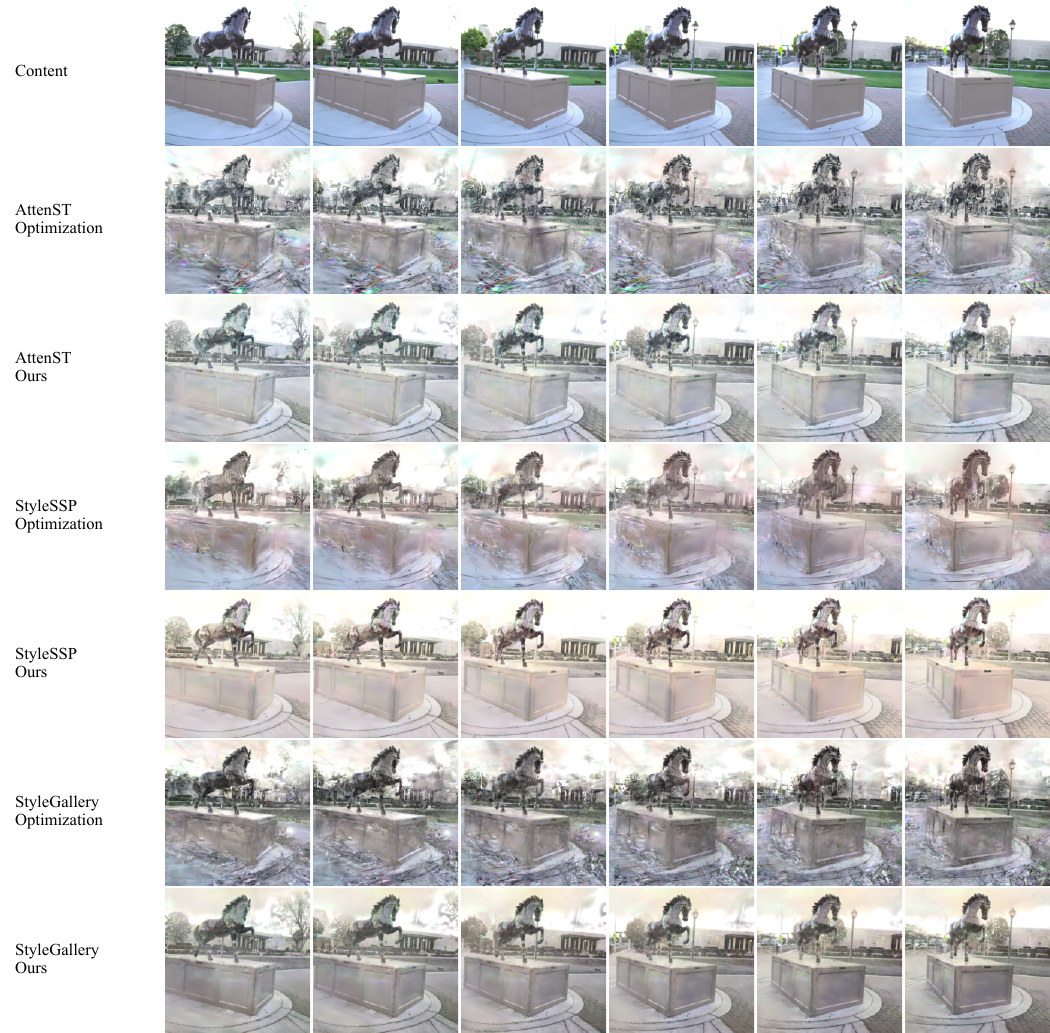}
  \caption{
    Comparison between per-scene optimization and StyleLift3D on Horse. Rows: the un-stylized content, then the optimization and our inference for each of three 2D stylizers. Columns are six consecutive novel-view cameras. Optimization converges yet renders hazy and ghosted; ours stays clean and stable across the views.
  }
  \label{fig:horse_opt_1}
\end{figure*}

\begin{figure*}[tp]
  \centering
  \includegraphics[width=\textwidth]{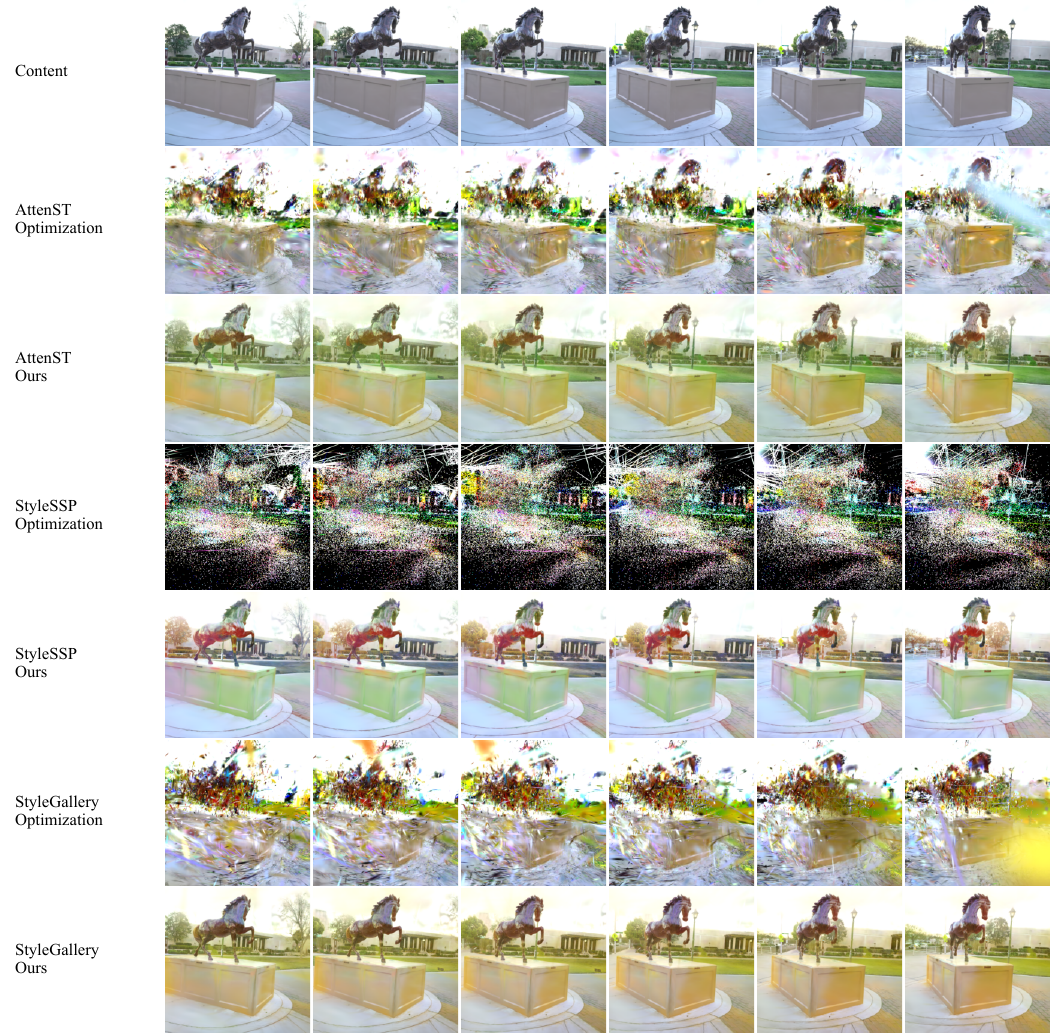}
  \caption{Same layout as Fig.~\ref{fig:horse_opt_1}, for the high-saturation style. Optimization no longer converges and degenerates into blotches, smears and noise; ours remains clean across all views for all stylizers.}
  \label{fig:horse_opt_2}
\end{figure*}

Figures~\ref{fig:horse_opt_1} and~\ref{fig:horse_opt_2} reveal two distinct failure modes. For the high-saturation reference, optimization is unstable: the loss evaluated on the supervision views rises from $0.030$ to $0.069$ for AttenST, $0.035$ to $0.090$ for StyleGallery, and $0.073$ to $0.445$ for StyleSSP. In the StyleSSP case, it jumps from $0.134$ to $0.473$ within a single $100$-iteration interval. The corresponding renders exhibit blotches, smearing, and severe noise artifacts, with degradation already visible at the fitted viewpoints. For the low-saturation reference, all three fits converge to losses between $2.2{\times}10^{-3}$ and $3.8{\times}10^{-3}$, roughly an order of magnitude below their values at iteration $100$. Nevertheless, novel-view renders still exhibit haze, ghosting and duplication of the horse, and color speckle in regions that should be neutral gray.

The low-saturation case is particularly informative: minimizing the fitting loss does not ensure consistent novel-view appearance. Independently stylized views can provide conflicting appearance targets, and unrestricted geometry updates may accommodate these discrepancies at the expense of scene structure. The observed ghosting and duplication are consistent with this explanation, although fitting losses alone cannot establish the underlying cause. Similar failure patterns across all three stylizers also suggest that the issue is not specific to a single guidance method.

In contrast, StyleLift3D fuses the guidance in 3D and bounds geometry updates. Its renders remain visually stable across the novel views for both references and all three stylizers, including the StyleSSP setting in which direct optimization becomes unstable. The closely spaced viewpoints expose visible popping in the optimization baseline, whereas StyleLift3D maintains more consistent appearance along the evaluated trajectory. A residual warm cast remains for the low-saturation reference, rather than fully matching its neutral gray palette. Nevertheless, these results are obtained in a single forward pass of the lifting network, without per-scene fitting or tuning.

\begin{figure*}[tp]
  \centering
  \includegraphics[width=.94\textwidth,height=.81\textheight,keepaspectratio]{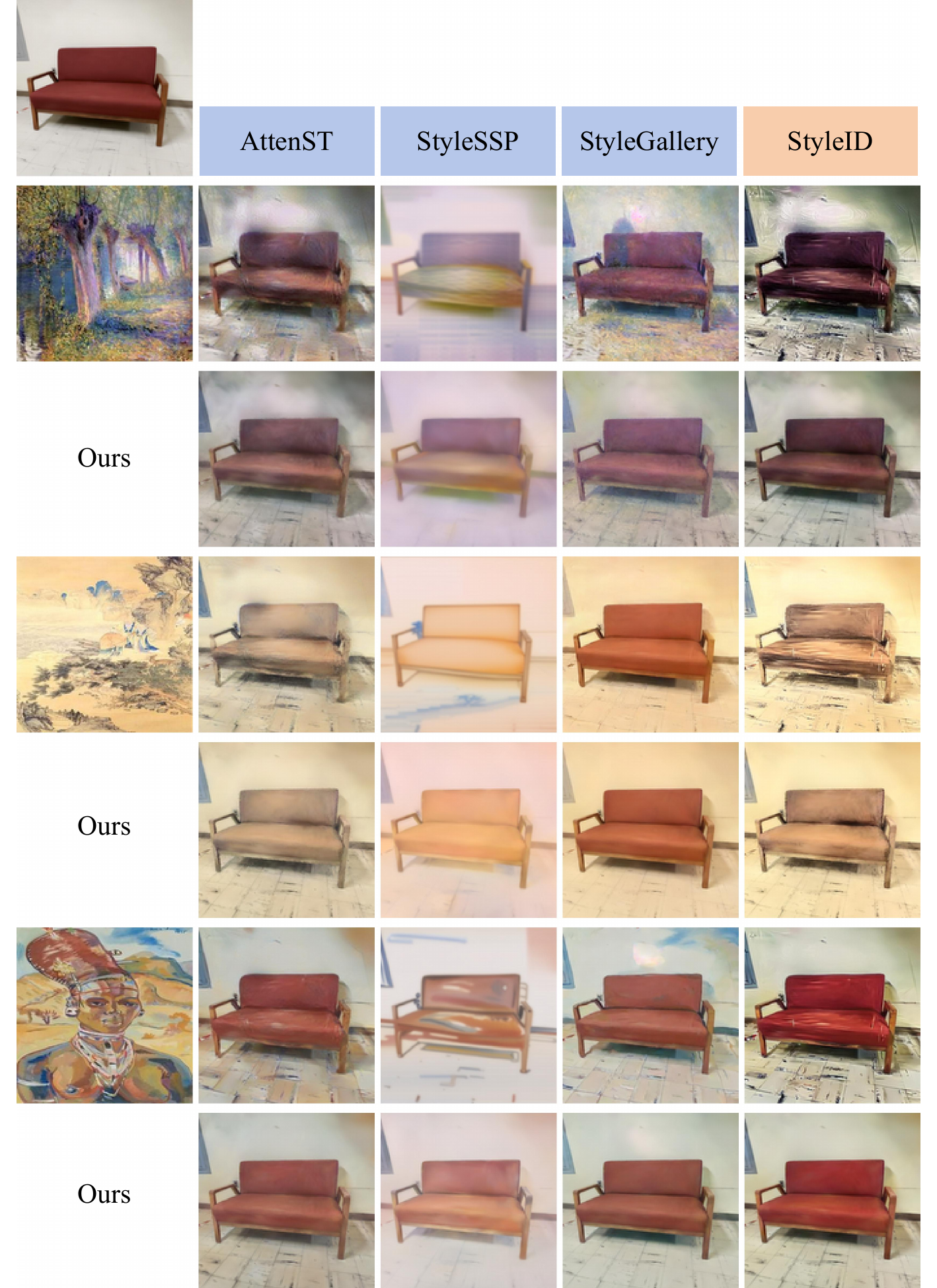}
  \caption{
  Qualitative results with different 2D stylizers. The four columns correspond to AttenST, StyleSSP, StyleGallery, and StyleID, while the three style references shown in the left column are Style~5, Style~20, and Style~27 from top to bottom. For each style, the upper row shows the stylized input and the lower row shows the corresponding StyleLift3D render. All results use the same content scene, camera viewpoint, and StyleLift3D checkpoint. StyleLift3D preserves the distinct appearance induced by each stylizer, including StyleID, a diffusion-based stylizer unseen during training.
  }
  \label{fig:supp_2d3d}
\end{figure*}

\paragraph{Compatibility with different 2D stylizers.}
StyleLift3D accepts stylized multi-view images through a shared interface, allowing the 2D guidance generator to be replaced without modifying or retraining the lifting network. Figure~\ref{fig:supp_2d3d} isolates this factor on a sofa scene by fixing the content scene, camera view, and three style references across AttenST, StyleSSP, and StyleGallery. The references are selected to illustrate both pronounced stylization and clearly differentiated appearances across stylizers.

The three methods produce distinct visual characteristics in these examples. AttenST introduces soft, woven textures and extends the reference palette beyond the sofa into the surrounding room: Style~5 shifts the white walls toward lilac, whereas Style~20 produces a much lighter appearance. StyleSSP induces stronger palette shifts while largely retaining the original shading, producing smoother, less granular textures. Its sofa becomes ochre under Style~20 and lilac-gray under Style~5. StyleGallery instead introduces finer painterly patterns, generally with lower saturation. Under Style~27, it largely retains the red sofa while cooling the surrounding walls; under Style~5, the walls shift toward green-gray. With the other inputs held fixed, these differences illustrate the range of appearance guidance available through the choice of 2D stylizer. The corresponding StyleLift3D renders retain these distinct characteristics.

As a preliminary probe of out-of-distribution compatibility with stylizers beyond those used to generate our training data, we evaluate StyleID~\citep{styleid2024}, which performs style transfer through reference attention injection in a pretrained diffusion model. We disable text conditioning so that appearance guidance is derived from the style-reference image, and feed its outputs into the unchanged lifting network. As shown in the rightmost column of Figure~\ref{fig:supp_2d3d}, StyleLift3D transfers the appearance of this unseen stylizer into 3D without retraining or stylizer-specific adaptation. Some of its more pronounced local changes are attenuated, as the comparison of guidance and rendered views below illustrates.

\paragraph{Effects of lifting on structure and appearance.}
Figure~\ref{fig:supp_2d3d} pairs the stylized guidance with the corresponding StyleLift3D renders, enabling direct comparison before and after lifting. We quantify these changes over all sixteen views and the three style references shown in the figure.

The most consistent improvement is in agreement with the original content structure. Averaged over all four stylizers, the gradient-magnitude correlation increases from $0.734$ for the guidance to $0.875$ for the renders. This increase holds for every stylizer: from $0.778$ to $0.855$ for AttenST, $0.714$ to $0.855$ for StyleSSP, $0.817$ to $0.911$ for StyleGallery, and $0.628$ to $0.877$ for StyleID. These results indicate stronger preservation of local image structure after lifting. Visually, mottling and splatter in regions such as the floor are reduced, while the underlying scene layout remains clear. This behavior is consistent with aggregating independently stylized views in a shared 3D representation while constraining changes to the geometry of the input scene.

To assess the magnitude of appearance changes, we measure the mean absolute pixel deviation from the original content for both guidance and renders. The guidance deviations are $32.2$, $38.8$, and $25.8$ on a $0$--$255$ scale for AttenST, StyleSSP, and StyleGallery, respectively. The corresponding render-to-guidance ratios of these deviations are $103\%$, $100\%$, and $102\%$, indicating that lifting largely maintains the magnitude of their appearance changes. Although these ratios do not measure exact style fidelity, visual comparisons show that the reference-dependent palettes remain recognizable, including the plum tones of Style~5, the ochre palette of Style~20, and the red tones of Style~27.

StyleID exhibits stronger attenuation. Its guidance deviation is $35.1$, within the range of the three training stylizers, but the render deviation decreases to $28.9$, yielding a ratio of $82\%$. The resulting appearance-change magnitude remains within the $26.3$--$38.8$ range observed for their renders, and the dominant palette changes remain visible. Thus, StyleLift3D can process StyleID guidance directly, but does not preserve its input changes to the same extent as those of the training stylizers.

Fine-scale image variation follows a similar pattern. The Laplacian standard deviation changes modestly for the three training stylizers: from $0.075$ to $0.088$ for AttenST, $0.027$ to $0.032$ for StyleSSP, and $0.100$ to $0.094$ for StyleGallery. For StyleID, it decreases more substantially, from $0.245$ to $0.128$. Together with its lower initial structural correlation, these measurements indicate that StyleID introduces stronger local image changes, whose high-frequency components are more heavily attenuated during lifting. This difference may partly reflect a mismatch with the training guidance. Broadening the training distribution to include stylizers with stronger local structural and texture changes could therefore help improve transfer fidelity for such inputs.

\section{User study}
\label{sec:supp_user}

To evaluate the perceptual quality of different 3D stylization methods, we conducted a user study with 25 participants. The study was designed to assess three key aspects: style consistency, content preservation, and visual naturalness.

\paragraph{Study design.} 
Participants were shown a sequence of stylization results on an online platform. In each question, we provided: (1) a style reference image, (2) the original multi-view renders of the content scene, and (3) the stylized multi-view results generated by an anonymous method. To avoid bias, the method names were concealed, and the order of scenes, styles, and methods was randomized for each participant. The scene and style assigned to each method were selected at random. All participants were instructed to answer based on their first impression and were informed that their responses would be anonymously stored for academic research purposes only.

\paragraph{Questionnaire.} 
The original questionnaire comprised 20 image groups across four methods. The additional Styl3R ratings cover five image groups per participant. For each group, they were asked to rate the anonymized result on a 5-point Likert scale (1 = worst, 5 = best) across three dimensions:
\begin{itemize}
    \item \textbf{Style Consistency}: ``To what extent does the result reflect the style of the reference image?'' (1 = Completely inconsistent, 5 = Completely consistent).
    \item \textbf{Content Preservation}: ``To what extent does the result preserve the content structure of the original scene?'' (1 = Completely lost, 5 = Completely preserved).
    \item \textbf{Visual Naturalness}: ``How natural does the result look?'' (1 = Very unnatural, 5 = Very natural).
\end{itemize}

\paragraph{Statistical analysis.} 
For each method and criterion, we averaged the five ratings from each participant and then averaged across the 25 participants. The overall score sums the three criterion means with equal weights.

\begin{figure*}[tp]
  \centering
  \includegraphics[width=\linewidth]{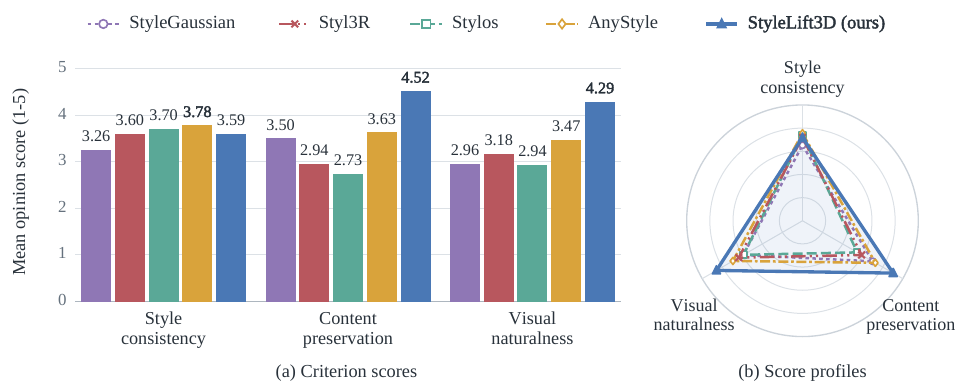}
  \caption{User study. Mean opinion scores on a 5-point Likert scale (higher is better) for StyleGaussian, Styl3R, Stylos, AnyStyle, and StyleLift3D, evaluated on style consistency, content preservation, and visual naturalness. (a) Category-wise scores, with means rounded to two decimal places above the bars and the highest score in each category shown in bold. (b) The same scores overlaid in a shared radar plot. StyleLift3D receives the highest scores for content preservation and visual naturalness.
  }
  \label{fig:user-study}
\end{figure*}

\paragraph{Results and discussion.}
Figure~\ref{fig:user-study} compares all five methods. Styl3R scored 3.600 for style consistency, 2.944 for content preservation, and 3.176 for visual naturalness, yielding 9.720 out of 15 overall. Its style consistency was close to StyleLift3D (3.592). AnyStyle received the highest style consistency rating (3.784), while StyleLift3D led in content preservation (4.520), visual naturalness (4.288), and overall score (12.400 out of 15).

\section{Training details}
\label{sec:supp_training}

\paragraph{Objective and optimization.}
All trainable components are jointly optimized end-to-end using the objective described in Sec. 3.5, which combines pixel-level $\mathcal{L}_1/\mathcal{L}_2$ reconstruction against the stylized target views, the style loss, and the splitter gate regularizer. Both the 2D stylization and depth estimation are performed offline. For each (scene, style) pair, the multi-view stylized images are precomputed and treated as fixed supervision, so the 2D stylizers are not part of the training graph. The pretrained patch-level feature extractor in the lifting backbone is frozen, while its six-layer aggregator, the content encoder, octree-local attention module, decoder, prediction heads, and splitter are optimized jointly. 

We use AdamW with a peak learning rate of $10^{-4}$ and weight decay of $10^{-2}$. The learning rate is cosine-annealed to $15\%$ of its peak value,
with the content encoder using a learning rate equal to one tenth of the global rate. Gradients are clipped to a global $\ell_2$ norm of 5. We set $\lambda_1 = 1.0$ and $\lambda_2 = 0.5$ for the pixel-wise $\mathcal{L}_1$ and $\mathcal{L}_2$ terms, respectively. The overall style-loss weight is $\lambda_{\mathrm{style}} = 1.0$, with $\lambda_{\mathrm{nnfm}} = 2.0$, $\lambda_{\mathrm{content}} = 0.1$, and $\lambda_{\mathrm{tv}} = 10^{-4}$ for the NNFM, VGG content, and total-variation terms, respectively. 

Training is performed for 100 epochs on 8 NVIDIA H200 GPUs and takes approximately four days to complete. Each micro-batch contains up to four style sets from the same content scene, allowing them to share scene geometry, content
tokens, and the octree structure. Gradients are accumulated over three micro-batches before each optimizer update. For each style set, ten views provide style evidence for lifting into 3D, while all sixteen views are rendered for supervision. At inference time, StyleLift3D requires only a single forward pass and performs no per-scene optimization.

\begin{figure}[tbp]
  \centering
  \includegraphics[width=\linewidth]{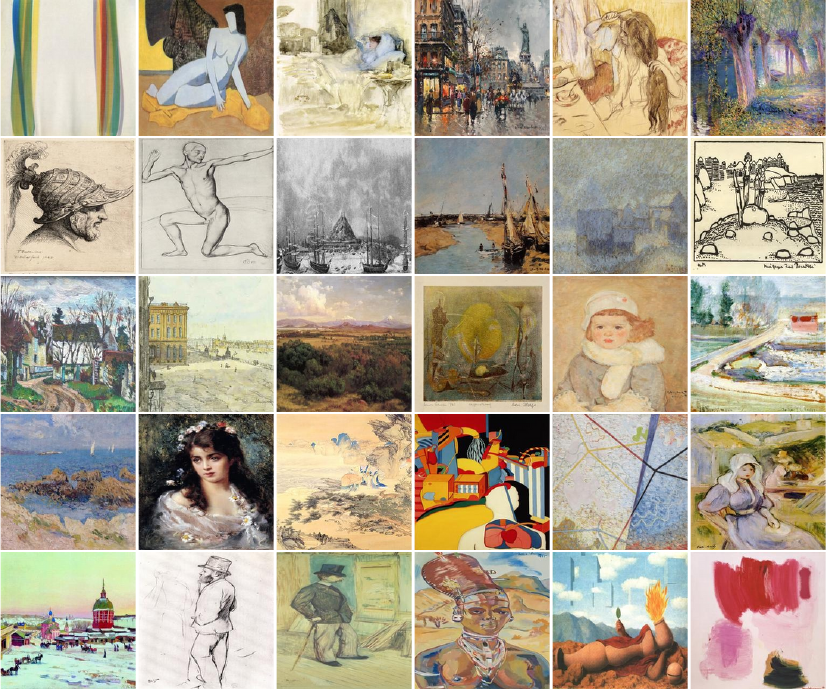}
  \caption{Style-reference gallery used to construct the training dataset.
  We sample 30 style images from WikiArt, covering diverse
  artistic appearances including paintings, sketches, abstract compositions,
  and illustration-like styles. }
  \label{fig:dataset_styles}
\end{figure}

\paragraph{Training datasets.}
Our training dataset is constructed from 100 reconstructed 3DGS scenes. Each scene contains a base Gaussian representation with spherical harmonics of degree 3, sixteen registered content views with corresponding depth maps, and ninety sets of stylized multi-view images. These ninety sets are generated from thirty style references sampled from WikiArt~\citep{wikiart}, each processed independently by three off-the-shelf 2D stylizers: AttenST, StyleSSP, and StyleGallery. The 30 style references are shown in Figure~\ref{fig:dataset_styles} and cover a diverse range of artistic appearances. Consequently, each style reference yields three distinct stylization variants for the same scene, and the complete set is available for every training scene. The resulting dataset contains $100 \times 30 \times 3 = 9{,}000$ (scene, style, stylizer) combinations and $9{,}000 \times 16 = 144{,}000$ stylized images. For each combination, ten views are used as style evidence during lifting, while all sixteen views are used for rendering supervision.

\begin{figure}[tbp]
  \centering
  \includegraphics[width=\linewidth]{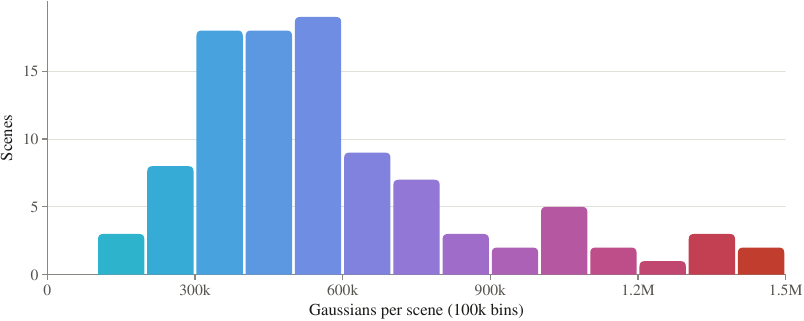}
  \caption{Distribution of Gaussian counts across the 100 training scenes.
  The reconstructed scenes contain 168k to 1.50M Gaussian primitives, with
  a median of 506k and a mean of 589k. The histogram uses 100k-wide bins,
  illustrating the substantial variation in scene reconstruction complexity.}
  \label{fig:dataset_gs}
\end{figure}

The scenes cover a broad range of reconstruction complexity. Their base Gaussian representations contain between 168k and 1.50M primitives, with a median of
506k, a mean of 589k, and a standard deviation of 301k. The distribution is shown in Figure~\ref{fig:dataset_gs}. The original content views and depth maps are stored at scene-specific native resolutions, ranging from $956 \times 536$ to $1600 \times 899$ across 45 distinct sizes. Within each scene, all sixteen views and their depth maps share the same resolution.

For training, the precomputed stylized images have a resolution of $512 \times 512$, following preprocessing with a centered square crop and resizing. The stored depth maps undergo the same crop and are bilinearly resized to the stylized-image resolution during loading. For an original image of size $W \times H$, the crop has side length $S = \min(W,H)$. Camera intrinsics are adjusted by subtracting the crop offset from the principal point and scaling both the focal lengths and the shifted principal point by $512/S$. This keeps the stylized images, depth maps, and camera projections aligned. Both the depth maps used for backprojection and the rendered RGB and depth maps are therefore $512 \times 512$ in our experiments.

\paragraph{Ablation datasets.}
For the ablation experiments, we construct a deterministic subset of the full training datasets containing 50 scenes and 15 style references. To preserve the distribution of scene complexity, all 100 scenes are first sorted by the number of Gaussian primitives, with scene name used as a secondary key, and adjacent scenes are grouped into pairs. One scene is then sampled from each pair using \texttt{random.Random(42)}, yielding 50 scenes in total. An independent \texttt{random.Random(42)} instance selects 15 of the 30 style references, with indices \{00, 01, 02, 03, 04, 07, 08, 13, 17, 18, 20, 23, 24, 27, 28\}. For every selected scene and style reference, we retain the outputs of all three training stylizers, AttenST, StyleSSP, and StyleGallery, together with all sixteen views. The ablation subset therefore contains $50 \times 15 \times 3 = 2{,}250$ (scene, style, stylizer) combinations and $2{,}250 \times 16 = 36{,}000$ stylized images, exactly one quarter of the corresponding full training corpus.

\section{Multi-view consistency}
\label{sec:supp_consistency}

\paragraph{Evaluation protocol.}
Following prior work, we evaluate multi-view consistency using optical-flow-based warping errors. RAFT~\citep{teed2020raft}, with the \texttt{raft-things} weights and 32 refinement iterations, estimates optical flow from frame $i$ to frame $j$. We then forward-warp frame $i$ using softmax splatting~\citep{niklaus2020softmax}, with weights $\exp(-\alpha,\ell_1)$ and $\alpha=10$ to downweight unreliable correspondences. LPIPS~\citep{lpips2018} with VGG features and RMSE are computed between the warped frame and frame $j$, excluding pixels not covered by the splat. We evaluate both short-range pairs ($i \to i+1$) and long-range pairs ($i \to i+7$). All results in Tables~\ref{tab:consist_short} and~\ref{tab:consist_long} use this evaluation protocol for each of the eight scenes.

\paragraph{Controlled diagnostic experiment.}
Optical-flow-based warping metrics are intended to measure whether rendered appearance remains coherent across viewpoints. To examine how strongly these metrics depend on image content itself, we construct a controlled setting in which the underlying 3D consistency is fixed by design. Specifically, we render a single cube using one camera trajectory and one lighting configuration, while varying only the spatial frequency of its surface albedo. Over 48 frames, the camera travels $120^\circ$ around the cube, giving an angular separation of $2.55^\circ$ for short-range pairs and $17.8^\circ$ for long-range pairs. We compare three albedos: a crisp procedural checkerboard and two progressively smoothed versions obtained by low-pass filtering the same procedural pattern over balls of radius $0.05$ and $0.10$ in object space.

\begin{figure*}[tp]
  \centering
  \includegraphics[width=\textwidth]{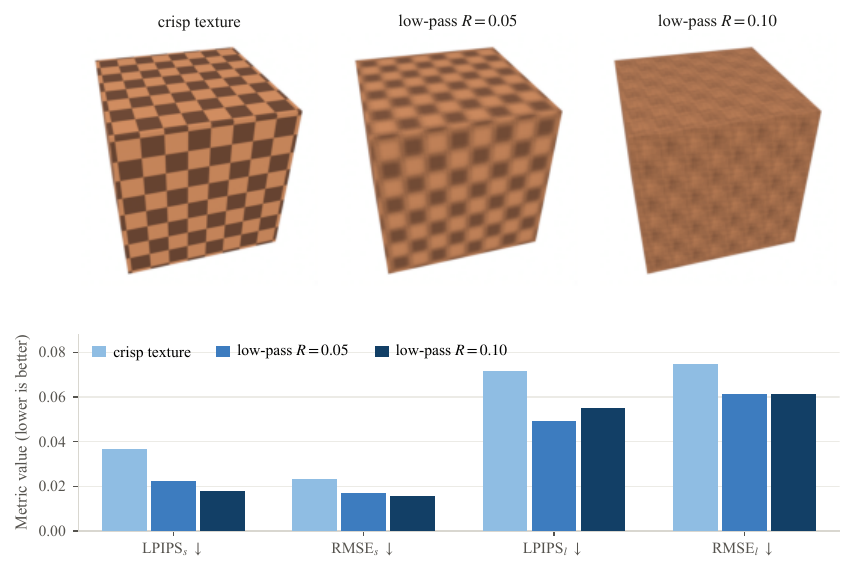}
  \caption{Surface-texture sensitivity of the warping-based evaluation.
  \textbf{Top:} the same cube view with a crisp checker and two smoothed
  albedos. Smoothing is applied in object space, not to rendered images.
  \textbf{Bottom:} the corresponding short- and long-range scores.
  Despite unchanged geometry, smoothing lowers errors.}
  \label{fig:consist_analysis}
\end{figure*}

Importantly, the low-pass operation is applied \emph{within the material}: the procedural pattern is averaged locally in object space and subsequently evaluated by the renderer as ordinary surface appearance. The right two columns of Figure~\ref{fig:consist_analysis} are therefore genuine renders of smoother albedos rather than filters applied to completed images. Geometry, camera trajectory, lighting, and the rendering process are otherwise identical across all three variants. Hence, all sequences are generated from equally coherent 3D representations by construction; only their surface-frequency statistics differ.

\paragraph{Texture sensitivity under fixed geometry.}
Despite identical underlying geometry and camera motion, the resulting warping scores vary substantially with albedo frequency. Both low-pass variants obtain lower errors than the crisp checkerboard on all four measures. Relative to the crisp variant, the errors differ by factors of $1.66/1.35/1.46/1.22$ (LPIPS$_s$/RMSE$_s$/LPIPS$_l$/RMSE$_l$) for $R{=}0.05$ and $2.07/1.47/1.30/1.22$ for $R{=}0.10$ (Table~\ref{tab:consist_counterexample}). Thus, reducing high-frequency surface detail alone can substantially improve the reported consistency scores.

Two additional observations illustrate that this dependence is not a simple monotonic preference for smoother images. First, for long-range LPIPS, the more strongly smoothed $R{=}0.10$ variant performs worse than $R{=}0.05$ ($0.05503$ vs.\ $0.04922$). Second, long-range RMSE is nearly insensitive to the difference between the two smoothed textures: their scores differ by less than $10^{-6}$ ($0.0612560$ vs.\ $0.0612567$). At this larger viewpoint separation, the similarity of these values suggests that the residual is increasingly governed by image structures shared across the variants, such as silhouettes and large-scale motion, rather than by the remaining surface texture.

\begin{table*}[htb]
  \centering
  \caption{Effect of surface smoothing on warping-based scores for the same
  cube, lighting, and camera trajectory. Subscripts $s$ and $l$ denote frame
  offsets of 1 and 7, respectively.}
  \label{tab:consist_counterexample}
  \small
  \setlength{\tabcolsep}{6pt}
  \renewcommand{\arraystretch}{1.15}
  \begin{tabularx}{\textwidth}{l*{4}{>{\centering\arraybackslash}X}}
    \toprule
    \multirow{2}{*}{\textbf{Surface albedo}}
    & \multicolumn{2}{c}{\textbf{Short-range}}
    & \multicolumn{2}{c}{\textbf{Long-range}} \\
    \cmidrule(lr){2-3}\cmidrule(l){4-5}
    & $\mathrm{LPIPS}_{s}\!\downarrow$
    & $\mathrm{RMSE}_{s}\!\downarrow$
    & $\mathrm{LPIPS}_{l}\!\downarrow$
    & $\mathrm{RMSE}_{l}\!\downarrow$ \\
    \midrule
    Crisp checker
    & 0.03685 & 0.02310 & 0.07166 & 0.07465 \\
    Low-pass, $R=0.05$
    & 0.02218 & 0.01712 & 0.04922 & 0.06126 \\
    Low-pass, $R=0.10$
    & 0.01783 & 0.01576 & 0.05503 & 0.06126 \\
    \bottomrule
  \end{tabularx}
\end{table*}

\paragraph{Warp residuals are strongly texture-dependent.}
This behavior can be further examined directly through the warp residual. Over the short-range pairs (Table~\ref{tab:consist_flow}), the mean absolute residual decreases from $16.35$ for the crisp checkerboard to $13.40$ and $9.98$ as the low-pass radius increases. This trend closely accompanies the fraction of pixels containing an edge, which decreases from $8.74$ to $2.63$ and $1.65\%$, respectively. Removing the texture altogether, while keeping the same cube geometry and camera trajectory, further reduces the residual to $5.67$. The resulting $2.9\times$ variation in warp error is therefore induced purely by changes in surface appearance, without any change to the underlying 3D geometry or camera motion.

\begin{table}[H]
  \centering
  \caption{Edge density and mean absolute warp residual for short-range pairs
  ($i \to i+1$) in the controlled cube experiment. Edge pixels have a gradient
  magnitude above $10/255$. Only surface texture varies across rows.}
  \label{tab:consist_flow}
  \small
  \setlength{\tabcolsep}{3pt}
  \renewcommand{\arraystretch}{1.15}
  \begin{tabular*}{\columnwidth}{@{\extracolsep{\fill}}lcc@{}}
    \toprule
    \textbf{Surface albedo}
    & \textbf{Edge pixels (\%)}
    & \textbf{Warp residual} \\
    \midrule
    Crisp checker      & 8.74 & 16.35 \\
    Low-pass, $R=0.05$ & 2.63 & 13.40 \\
    Low-pass, $R=0.10$ & 1.65 &  9.98 \\
    No texture         & 1.59 &  5.67 \\
    \bottomrule
  \end{tabular*}
\end{table}

This sensitivity is consistent with the classical ambiguity of optical flow in weakly textured regions. Under the brightness-constancy formulation, a local image gradient primarily constrains the component of motion normal to that gradient, while textureless regions provide little local evidence for a unique two-dimensional displacement. Consequently, flow errors in low-texture regions can incur only a small image-space penalty. A stylization that suppresses texture may therefore obtain a lower warp residual without corresponding to a more coherent underlying 3D representation. In this sense, the metric jointly reflects view consistency and the image statistics that determine how strongly the estimated correspondence is constrained.

\begin{table*}[!t]
  \centering
  \caption{Short-range warping-based evaluation ($i \to i+1$) on eight scenes. Results use matched local interpolated views. Each stylization method category is visualized with a distinct color. Within each scene and metric, \textbf{bold} marks the best result and \underline{underlining} identifies the second-best result for that metric.}
  \label{tab:consist_short}
  \small
  \setlength{\tabcolsep}{2.5pt}
  \renewcommand{\arraystretch}{1.15}
  \begin{tabularx}{\textwidth}{l*{8}{>{\centering\arraybackslash}X}}
    \toprule
    \multirow{2}{*}{\textbf{Method}}
    & \multicolumn{2}{c}{\textbf{Train}}
    & \multicolumn{2}{c}{\textbf{Truck}}
    & \multicolumn{2}{c}{\textbf{M60}}
    & \multicolumn{2}{c}{\textbf{Ballroom}} \\
    \cmidrule(lr){2-3}\cmidrule(lr){4-5}
    \cmidrule(lr){6-7}\cmidrule(l){8-9}
    & $\mathrm{LPIPS}_{s}\!\downarrow$ & $\mathrm{RMSE}_{s}\!\downarrow$
    & $\mathrm{LPIPS}_{s}\!\downarrow$ & $\mathrm{RMSE}_{s}\!\downarrow$
    & $\mathrm{LPIPS}_{s}\!\downarrow$ & $\mathrm{RMSE}_{s}\!\downarrow$
    & $\mathrm{LPIPS}_{s}\!\downarrow$ & $\mathrm{RMSE}_{s}\!\downarrow$ \\
    \midrule
    \rowcolor{optcolor} StyleGaussian & 0.0526 & 0.0562 & 0.0306 & 0.0312 & 0.0345 & 0.0377 & 0.0284 & 0.0264 \\
\rowcolor{ffcolor} Styl3R & \textbf{0.0239} & \textbf{0.0261} & 0.0204 & \underline{0.0211} & \underline{0.0233} & \textbf{0.0233} & 0.0310 & 0.0221 \\
\rowcolor{ffcolor} Stylos & \underline{0.0303} & \underline{0.0369} & \underline{0.0197} & 0.0222 & 0.0274 & 0.0335 & \underline{0.0270} & \textbf{0.0194} \\
\rowcolor{ffcolor} AnyStyle & 0.0364 & 0.0494 & 0.0247 & 0.0313 & 0.0313 & 0.0452 & \textbf{0.0256} & 0.0287 \\
\rowcolor{ourscolor} StyleLift3D & 0.0338 & 0.0371 & \textbf{0.0190} & \textbf{0.0209} & \textbf{0.0230} & \underline{0.0307} & 0.0339 & \underline{0.0216} \\

    \midrule

    \multirow{2}{*}{\textbf{Method}}
    & \multicolumn{2}{c}{\textbf{Museum}}
    & \multicolumn{2}{c}{\textbf{Palace}}
    & \multicolumn{2}{c}{\textbf{Panther}}
    & \multicolumn{2}{c}{\textbf{Horse}} \\
    \cmidrule(lr){2-3}\cmidrule(lr){4-5}
    \cmidrule(lr){6-7}\cmidrule(l){8-9}
    & $\mathrm{LPIPS}_{s}\!\downarrow$ & $\mathrm{RMSE}_{s}\!\downarrow$
    & $\mathrm{LPIPS}_{s}\!\downarrow$ & $\mathrm{RMSE}_{s}\!\downarrow$
    & $\mathrm{LPIPS}_{s}\!\downarrow$ & $\mathrm{RMSE}_{s}\!\downarrow$
    & $\mathrm{LPIPS}_{s}\!\downarrow$ & $\mathrm{RMSE}_{s}\!\downarrow$ \\
    \midrule
    \rowcolor{optcolor} StyleGaussian & 0.0254 & 0.0375 & 0.0267 & 0.0315 & 0.0242 & 0.0227 & 0.0519 & 0.0584 \\
\rowcolor{ffcolor} Styl3R & \underline{0.0202} & \textbf{0.0216} & \textbf{0.0200} & \textbf{0.0204} & \underline{0.0201} & \underline{0.0211} & \textbf{0.0265} & \textbf{0.0336} \\
\rowcolor{ffcolor} Stylos & \textbf{0.0184} & \underline{0.0250} & 0.0221 & \underline{0.0223} & 0.0228 & 0.0228 & 0.0294 & \underline{0.0359} \\
\rowcolor{ffcolor} AnyStyle & 0.0240 & 0.0351 & 0.0239 & 0.0327 & 0.0225 & 0.0302 & 0.0423 & 0.0573 \\
\rowcolor{ourscolor} StyleLift3D & 0.0233 & 0.0323 & \underline{0.0212} & 0.0259 & \textbf{0.0193} & \textbf{0.0187} & \underline{0.0283} & 0.0421 \\

    \bottomrule
  \end{tabularx}

\end{table*}

\paragraph{LPIPS and RMSE can induce opposite rankings.}
A particularly clear example is obtained by rendering the same cube geometry with flat white faces bounded by black edge lines, which we refer to as the cel sequence. This sequence achieves an LPIPS$_s$ of $0.01250$, lower than all 40 method entries in Table~\ref{tab:consist_short}, yet its RMSE$_s$ is $0.04585$, nearly twice the crisp checkerboard's $0.02310$. Thus, LPIPS and RMSE give opposite rankings for the same two sequences despite their identical underlying geometry.

Because both residuals are computed from the same estimated flow field, this reversal cannot be attributed to differences in optical-flow estimation between the two metrics. Instead, it demonstrates that perceptual and pixelwise warp errors respond differently to the appearance statistics of the rendered sequence. The ranking induced by either metric is therefore not invariant to stylization, even when the underlying geometry and camera trajectory remain unchanged.

\paragraph{Full benchmark results.}
Tables~\ref{tab:consist_short} and~\ref{tab:consist_long} compare five methods on 16 interpolated target views per scene at $256\times256$ resolution. The eight scenes were included in fine-tuning. Each comparison uses the styles available for every method and guidance branch (44 for M60, 23 for Museum, 26 for Palace, and 50 for each remaining scene). StyleLift3D scores average its three guidance branches equally. Styl3R has the lowest long-range LPIPS and RMSE on Train, M60, Museum, Palace, Panther, and Horse. StyleLift3D has the lowest short-range LPIPS and RMSE on Truck and Panther.

\paragraph{Rationale for reporting these metrics.}
The controlled analysis above shows that optical-flow-based warping errors should not be interpreted as a texture-invariant measure of 3D view consistency in the stylized domain. Nevertheless, this does not make the measurements uninformative for comparison with prior work. The protocol was adopted by previous work, and the baselines considered here are evaluated using the same procedure. Reporting the corresponding measurements therefore enables a direct and reproducible comparison under the established protocol. For this reason, we follow the metric exactly as defined and report the complete results, including scene--metric combinations for which StyleLift3D does not obtain the lowest error.

\paragraph{Interpretation.}
We therefore do not use the ordering of Tables~\ref{tab:consist_short} and~\ref{tab:consist_long} as direct evidence of superior or inferior view continuity, nor do we select or tune models using these metrics. In stylized imagery, a lower optical-flow warping error can arise from reduced texture complexity as well as from improved cross-view coherence. We consequently rely on the user study in Section~\ref{sec:supp_user} for perceptual evaluation of the rendered results, while reporting the warping metrics primarily for compatibility with existing evaluation protocols. More generally, when such metrics are applied to stylized scenes, reporting complementary information about output image statistics may help distinguish improvements in correspondence from changes in the measured error caused primarily by simpler surface textures.

\begin{table*}[!t]
  \centering
  \caption{Long-range warping-based evaluation ($i \to i+7$) on the same eight scenes.}
  \label{tab:consist_long}
  \small
  \setlength{\tabcolsep}{2.5pt}
  \renewcommand{\arraystretch}{1.15}
  \begin{tabularx}{\textwidth}{l*{8}{>{\centering\arraybackslash}X}}
    \toprule
    \multirow{2}{*}{\textbf{Method}}
    & \multicolumn{2}{c}{\textbf{Train}}
    & \multicolumn{2}{c}{\textbf{Truck}}
    & \multicolumn{2}{c}{\textbf{M60}}
    & \multicolumn{2}{c}{\textbf{Ballroom}} \\
    \cmidrule(lr){2-3}\cmidrule(lr){4-5}
    \cmidrule(lr){6-7}\cmidrule(l){8-9}
    & $\mathrm{LPIPS}_{l}\!\downarrow$ & $\mathrm{RMSE}_{l}\!\downarrow$
    & $\mathrm{LPIPS}_{l}\!\downarrow$ & $\mathrm{RMSE}_{l}\!\downarrow$
    & $\mathrm{LPIPS}_{l}\!\downarrow$ & $\mathrm{RMSE}_{l}\!\downarrow$
    & $\mathrm{LPIPS}_{l}\!\downarrow$ & $\mathrm{RMSE}_{l}\!\downarrow$ \\
    \midrule
    \rowcolor{optcolor} StyleGaussian & 0.0772 & 0.0836 & 0.0528 & 0.0553 & 0.0990 & 0.1103 & 0.0413 & 0.0452 \\
\rowcolor{ffcolor} Styl3R & \textbf{0.0425} & \textbf{0.0485} & \underline{0.0367} & \textbf{0.0360} & \textbf{0.0739} & \textbf{0.0884} & 0.0380 & \underline{0.0325} \\
\rowcolor{ffcolor} Stylos & 0.0672 & 0.0995 & \textbf{0.0360} & 0.0412 & 0.0847 & \underline{0.0982} & \textbf{0.0308} & \textbf{0.0286} \\
\rowcolor{ffcolor} AnyStyle & 0.1237 & 0.1428 & 0.0471 & 0.0560 & 0.0937 & 0.1182 & \underline{0.0362} & 0.0445 \\
\rowcolor{ourscolor} StyleLift3D & \underline{0.0642} & \underline{0.0816} & 0.0375 & \underline{0.0388} & \underline{0.0782} & 0.0989 & 0.0412 & 0.0358 \\
    \midrule
    \multirow{2}{*}{\textbf{Method}}
    & \multicolumn{2}{c}{\textbf{Museum}}
    & \multicolumn{2}{c}{\textbf{Palace}}
    & \multicolumn{2}{c}{\textbf{Panther}}
    & \multicolumn{2}{c}{\textbf{Horse}} \\
    \cmidrule(lr){2-3}\cmidrule(lr){4-5}
    \cmidrule(lr){6-7}\cmidrule(l){8-9}
    & $\mathrm{LPIPS}_{l}\!\downarrow$ & $\mathrm{RMSE}_{l}\!\downarrow$
    & $\mathrm{LPIPS}_{l}\!\downarrow$ & $\mathrm{RMSE}_{l}\!\downarrow$
    & $\mathrm{LPIPS}_{l}\!\downarrow$ & $\mathrm{RMSE}_{l}\!\downarrow$
    & $\mathrm{LPIPS}_{l}\!\downarrow$ & $\mathrm{RMSE}_{l}\!\downarrow$ \\
    \midrule
    \rowcolor{optcolor} StyleGaussian & 0.0779 & 0.0905 & 0.0403 & 0.0582 & \underline{0.0160} & 0.0296 & 0.1152 & 0.1113 \\
\rowcolor{ffcolor} Styl3R & \textbf{0.0516} & \textbf{0.0620} & \textbf{0.0255} & \textbf{0.0372} & \textbf{0.0142} & \textbf{0.0246} & \textbf{0.0554} & \textbf{0.0636} \\
\rowcolor{ffcolor} Stylos & \underline{0.0573} & \underline{0.0692} & \underline{0.0307} & \underline{0.0434} & 0.0177 & 0.0310 & 0.0806 & 0.0904 \\
\rowcolor{ffcolor} AnyStyle & 0.0982 & 0.1106 & 0.0376 & 0.0575 & 0.0189 & 0.0338 & 0.1063 & 0.1240 \\
\rowcolor{ourscolor} StyleLift3D & 0.0608 & 0.0748 & 0.0403 & 0.0549 & 0.0193 & \underline{0.0273} & \underline{0.0686} & \underline{0.0841} \\
    \bottomrule
  \end{tabularx}

\end{table*}

\section{Inference and end-to-end runtime}
\label{sec:supp_runtime}

We measured runtime on NVIDIA GeForce RTX 4090 GPUs using three Tanks and Temples scene--style pairs: M60 with style 44, Train with style 41, and Truck with style 42. We ran each 3D pipeline twice per pair in separate processes, timing from program entry through model loading, input preparation, inference, rendering, and saving the ten images, as shown in Table~\ref{tab:runtime_e2e}. StyleGaussian and StyleLift3D start from existing 3DGS assets. Asset construction and StyleGaussian's scene-specific training are offline costs excluded from the table.

Among the methods in Table~\ref{tab:runtime_e2e}, only StyleLift3D includes the time to generate 2D guidance in its reported end-to-end total. We treat the guidance views, like the existing 3DGS scene, as inputs to StyleLift3D. We therefore report guidance generation separately as an input preparation cost. For StyleGaussian, we measure only the cost of running inference on an already trained scene using its scene-specific artistic checkpoint. Including the training required for a new scene brings the overall cost to hours.

\begin{table}[!htbp]
\centering
\caption{Mean time (seconds) to produce ten RGB views per scene--style pair. \textbf{(A)} measures generation and saving of ten 2D guidance images. \textbf{(B)} measures the time from model readiness through inference, rendering, and saving all ten output images. \textbf{(C)} starts at 3D program launch and includes initialization, model loading, and all of (B).}
\label{tab:runtime_e2e}
\renewcommand{\arraystretch}{1.45}
\setlength{\tabcolsep}{3pt}
\small
\begin{tabular*}{\columnwidth}{@{\extracolsep{\fill}}lrrr@{}}
\toprule
Method
  & \shortstack{(A) 2D\\guidance}
  & \shortstack{(B) 3D after\\loading}
  & \shortstack{(C) 3D incl.\\loading} \\
\midrule
StyleGaussian & --- & 15.56 & 80.45 \\
Styl3R & --- & 92.98 & 149.65 \\
Stylos & --- & 12.26 & 98.68\\
AnyStyle & --- & 7.35 & 193.14 \\
\midrule
Ours + AttenST & 795.63 & 6.58 & 45.63 \\
Ours + StyleSSP & 636.28 & 14.60 & 52.21 \\
Ours + StyleGallery & 984.42 & 5.79 & 25.27 \\
\bottomrule
\end{tabular*}
\end{table}

\section{Limitations and failure cases}
\label{sec:supp_limitations}

\begin{figure}[H]
  \centering
  \includegraphics[width=\linewidth]{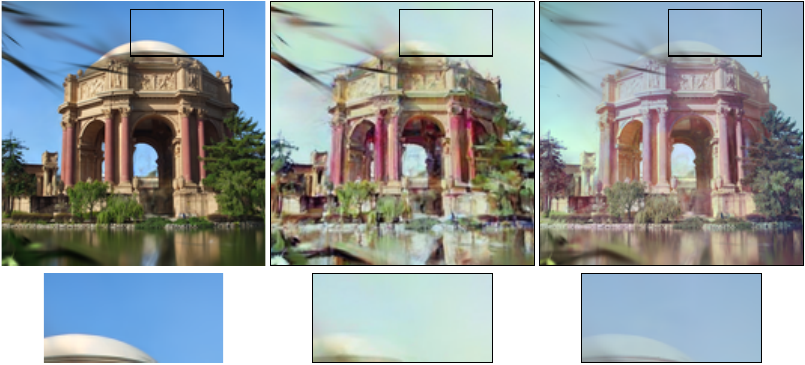}
  \caption{Reduced sky stylization on Palace with AttenST
  guidance. From left to right: original content, stylized 2D guidance,
  and the StyleLift3D render. The bottom row enlarges the boxed sky
  region. The render preserves the warm appearance of the facade,
  trees, and water but retains more of the original blue-violet sky
  than is visible in the corresponding 2D guidance.}
  \label{fig:supp_palace_sky}
\end{figure}

\paragraph{Reduced sky stylization in open scenes.}
Sky regions can exhibit weaker stylization than the rest of an open scene. In the Palace example in Figure~\ref{fig:supp_palace_sky}, the sky occupies roughly one third of the image but is represented by only $23{,}931$ of $691{,}613$ input Gaussians ($3.5\%$). Such a sparse representation may limit the capacity of StyleLift3D, which predicts residual updates to existing Gaussians, to reproduce localized appearance changes. In addition, the independently stylized guidance is less consistent across views: across all style variants, the stylization-induced color shift shows $1.84\times$ greater cross-view variation in the sky than in the remaining regions of the same scene.

As illustrated in Figure~\ref{fig:supp_palace_sky}, the 2D guidance suppresses the original blue sky and introduces a warmer palette, whereas our render retains a stronger blue-violet cast while preserving the stylized appearance elsewhere. Across the same variants, StyleLift3D retains $76\%$ of the guidance-induced color-change magnitude in the sky, compared with $99\%$ in non-sky regions. We find no missing depth values or unmatched Gaussian tokens, suggesting that this behavior is not caused by incomplete lifting or decoding. Instead, sparse sky geometry together with inconsistent multi-view guidance may encourage conservative updates toward the original appearance. Potential improvements include view-consistent sky guidance and agreement-aware weighting of lifted style features across views.

\end{document}